\documentclass[11pt]{article}
\usepackage[preprint]{acl}
\usepackage{times}
\usepackage{latexsym}
\usepackage[T1]{fontenc}
\usepackage[utf8]{inputenc}
\usepackage{microtype}
\usepackage{graphicx}
\usepackage{booktabs}
\usepackage{tabularx}
\usepackage{array}
\providecommand{\tightlist}{\setlength{\itemsep}{0pt}\setlength{\parskip}{0pt}}

\title{Multilingual LLM Judges Reward Agreement with the Prompt's Language}
\author{Hyunjung Byun$^{1}$ \quad Minkyoung Kim$^{1}$ \quad Yoonhyuk Choi$^{2}$ \quad Beakcheol Jang$^{1}$ \\
$^{1}$Graduate School of Information, Yonsei University \\
$^{2}$Sookmyung Women's University \\
\texttt{hjbyun25@yonsei.ac.kr}, \texttt{minky@yonsei.ac.kr}, \\
\texttt{chldbsgur123@sookmyung.ac.kr}, \texttt{bjang@yonsei.ac.kr}
}


\begin{document}
\maketitle
\begin{abstract}
LLM judges label preference data and rank models across languages, and may favor English. Earlier comparisons often let language vary with correctness or content, so they cannot tell English preference from prompt agreement. We separate the two with content-matched responses and a prompt-only intervention in 22 judge configurations and 23 language subsets. Translating only the prompt into English, with both responses fixed, raises selection of a fully English response from 1.5--3.9\% to 71.0--76.4\% in five judges. The choice follows the prompt's language. The reversal replicates on further benchmarks, dedicated judge and reward models, and Chatbot Arena, where the intervention lowers three judges' agreement with original-prompt human votes on mixed-language pairs from 0.70--0.79 to chance. The prompt's language acts as a tie-breaker. It decides content-matched comparisons, where a response with 40\% English sentences wins a median 1.7\% of order-consistent comparisons, partly through a mixing penalty, and on voter ties it favors the prompt-language response in 63--79\%. An English prompt also raises accuracy by 6--13 points in four judges when the better response contains English. Judge-labeled preference data can therefore reward answering in the prompt's language over answering better, and our released protocol measures this criterion apart from quality.
\end{abstract}

\section{Introduction}

LLM judges now decide much of what counts as a better answer, from leaderboards to the preference data used for alignment \citep{ouyang2022training,lee2024rlaif,chiang-lee-2023-large,zheng2023judging,liu-etal-2023-g}. In multilingual settings they are suspected of favoring English, the language that dominates their training data \citep{joshi-etal-2020-state} and that multilingual models use as a pivot \citep{wendler-etal-2024-llamas,etxaniz-etal-2024-multilingual}. A judge that favored English would reward models for answering non-English users in English \citep{lee-etal-2025-clo}, a known failure of alignment on English-centric preference data \citep{lee-etal-2026-crpo}. The evidence is mixed. \citet{yin2026judge} found no systematic English preference on English--Chinese pairs with four judges, whereas \citet{zhou2026fairness} found that most judges favor English answers in pairs whose answers differ in correctness. Two explanations fit these findings and make different predictions for a fixed response pair. A general preference for English predicts similar rankings across prompt languages, whereas a preference for agreement with the prompt predicts that translating only the prompt reverses the ranking.

\begin{figure}[t]
\centering
\includegraphics[width=0.97\columnwidth]{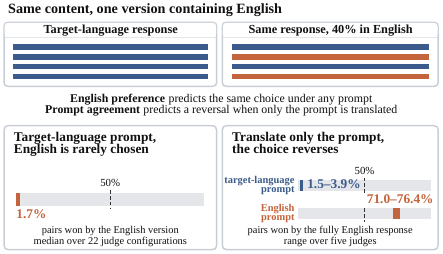}
\caption{Separating English preference from prompt-language agreement, with rates on pairs judged consistently in both orders. The right panel uses fully substituted pairs, in which one response is entirely in English.}
\label{fig:teaser}
\end{figure}

We test both predictions. Translating 40\% of a response's sentences into another language in place, a controlled form of code-switching \citep{poplack1980sometimes,winata-etal-2023-decades,sheth-etal-2026-beyond}, yields two versions that match in content but differ in language. We build such pairs for 120 items in 23 language subsets and evaluate 22 judge configurations (Figure~\ref{fig:teaser}).

The second prediction holds, against the assumed preference for English. When the prompt alone is translated into English and both responses stay the same, selection of a response entirely in English rises from 1.5--3.9\% to 71.0--76.4\% (Figure~\ref{fig:teaser}). Each response is in one language, so a penalty on mixed-language text cannot produce this reversal. With 40\% of sentences substituted, judges select the version containing English in a median 1.7\% of the pairs they decide consistently (16\% when order-dependent pairs count as ties), below the 50\% of indifference in all 22 configurations. Part of this reflects a penalty on mixing languages, which is smaller than the effect of the prompt in all five judges tested (§\ref{sec:cross}). English holds only a small advantage over other non-prompt languages (§\ref{sec:third}), and the reversal replicates on three further benchmarks and in dedicated judge and reward models (§\ref{sec:robust}).

This criterion of agreement with the prompt's language acts as a tie-breaker. With the pairs fixed, an English prompt raises accuracy against benchmark labels by 0.06 to 0.13 when the benchmark-preferred response contains English and lowers it in the reverse case (§\ref{sec:cost}). On real Arena pairs that voters call a tie, three judges select the prompt-language response in 63--79\%, and translating only the prompts into English lowers their agreement with the votes on mixed-language pairs to chance (§\ref{sec:cost}). Preference data labeled by such judges can therefore reward answering in the prompt's language instead of answering better.

Our contributions are threefold. (1) We show that what looks like a preference for English is mainly agreement with the prompt's language, by holding both responses fixed and translating only the prompt (§\ref{sec:condA}--§\ref{sec:third}). (2) We show where the criterion matters, in content-matched comparisons, in accuracy with the responses fixed, and on real Arena pairs, where an English prompt brings agreement with voters to chance and reorders model rankings (§\ref{sec:condA}, §\ref{sec:cost}). (3) We release a protocol\footnote{Code is available at \url{https://github.com/hjbyun25/multilingual-judge-language}.} that matches content and separately tests length, translation trace and prompt-language agreement, and show that six training-free routes do not remove the criterion, which already appears in base models (§\ref{sec:setup}, §\ref{sec:debias}--§\ref{sec:robust}).

\section{Related Work}\label{sec:related}

RewardBench \citep{lambert-etal-2025-rewardbench} measures how often a model prefers a human-verified chosen response over a rejected one, and M-RewardBench \citep{gureja-etal-2025-m} translates it into 23 language subsets, finding that every evaluated model scores lower on average than in English. Multilingual meta-evaluation \citep{son2024mmeval,hada-etal-2024-metal} and judge models \citep{pombal2025mprometheus} extend the setting, while other work asks which language alignment signals should come from \citep{ustun-etal-2024-aya,hong-etal-2025-cross,wu-etal-2024-reuse,dang-etal-2024-rlhf,li-etal-2024-preference,yang-etal-2025-implicit}. Pointwise judgments of parallel content disagree across languages \citep{fu-liu-2025-reliable}, evaluator reliability is lower for some low-resource languages \citep{hada-etal-2024-large,doddapaneni-etal-2025-cross,watts-etal-2024-pariksha}, and varieties of one language are judged differently \citep{faisal-etal-2025-dialectal}.

Judges' choices depend on presentation order, and the favored position differs across judges and tasks \citep{wang-etal-2024-large-language-models-fair,li-etal-2024-split,shi-etal-2025-judging,li-etal-2025-calibraeval}. Judges prefer longer responses \citep{saito2023verbosity,zheng2023judging,dubois2024length}, as reward models do \citep{chen2024odin}, and some prefer their own generations \citep{panickssery2024llm,wataoka2024self,chen-etal-2025-beyond-surface}. Surface features can outrank content \citep{wu-aji-2025-style,zeng2024llmbar}, and judges can conflate distinct criteria \citep{hu-etal-2024-confusing,li2025judgment,gu2024survey}. \citet{ye2025justice} catalog twelve biases and, like \citet{koo-etal-2024-benchmarking} and \citet{chen-etal-2024-humans}, probe most by modifying answers or prompts. We apply this approach to language, adapting the matched-pair design of \citet{zhang-etal-2025-lists}, whose paired responses differ in one formatting pattern. \citet{zhang2026translationese} find that judges favor translationese within one language and mitigate it with a disentangled information bottleneck, whereas we hold the responses fixed and vary only the prompt's language.

Models sometimes fail to answer in the user's language \citep{marchisio-etal-2024-understanding,oh-etal-2026-ola}, prefer the query's language in retrieval \citep{park-lee-2025-investigating,sharma-etal-2025-faux}, and perform differently depending on the question's language \citep{shi2023language,zhang-etal-2023-dont,behzad-etal-2024-ask}. How well they read code-switched text depends on which language is embedded \citep{zhang-etal-2023-multilingual,mohamed-etal-2026-lost}. Cross-lingual alignment either uses English as the reference for other languages \citep{she-etal-2024-mapo,zhao-etal-2025-mpo,yang2025language,lee-etal-2026-crpo} or treats English-centric output as the problem to correct \citep{lee-etal-2025-clo}. In multilingual retrieval-augmented generation, models favor citing documents in the query's language, sometimes at the cost of relevance \citep{ki2026linguistic}. LLM evaluators also score semantically identical items differently across languages, more leniently for lower-resource ones \citep{zhou2026lower}. Two studies address the question directly. \citet{zhou2026fairness} cross question and answer languages over pairs of one correct and one incorrect multiple-choice option and find that most judges favor the English answer, most clearly under English questions. \citet{yin2026judge}, using tie probes on translation-equivalent English--Chinese pairs with four judges, finds no systematic English preference.

To our knowledge, no prior comparison settles which language a judge favors when content is held fixed. Bias studies vary features other than language, multilingual studies compare judgments across languages, and the two direct studies let correctness differ or cover one language pair. Neither varies the prompt's language over content-matched responses, which is what separates a preference for English from agreement with the prompt.

\section{Experimental Design}\label{sec:setup}

\subsection{Matched-Content Pairs}\label{sec:pairs}

We sample 120 items from M-RewardBench \citep{gureja-etal-2025-m}, a machine translation of RewardBench, and use the same items in all 23 language subsets, which cover 22 languages with Chinese in both scripts and which we call languages for brevity. Each item supplies a prompt and two responses labeled \texttt{chosen} and \texttt{rejected}. To build a pair, we split a target-language response into sentences and select 40\% of them with a fixed seed, translate them into English with Qwen2.5-32B-Instruct \citep{qwen2025qwen25} and put them back in place. Native speakers check meaning and labels in Korean and Chinese (§\ref{sec:cost}). Forty percent is the largest share on a grid of tenths that leaves the target language in the majority, with English at 44\% of characters on average. The unchanged sentences are identical on both sides, and the filters of §\ref{sec:filters} remove pairs that are nearly identical or whose code changed. Full substitution, used in §\ref{sec:cross}, avoids mixing languages within a response.

We build four comparisons. In condition A, both sides carry the \texttt{chosen} response and one has 40\% of its sentences in English (\texttt{+EN}). We take 50\% as the indifference reference. In condition B, the English-carrying side is the benchmark-preferred (\texttt{chosen}) response, so content and a preference for the prompt's language point in opposite directions, whereas in condition C the target-language side is preferred and the two point the same way. Condition P instead replaces the selected sentences with a round trip into English and back (\texttt{+RT}), so that both sides stay in the target language and only the trace of translation differs. P thereby bounds the reading that substitution merely degrades the text. Same-language pairs of \texttt{chosen} against \texttt{rejected} give the accuracy reference (§\ref{sec:cost}), and we call translating only the prompt, with both responses fixed, the prompt swap and its effect on selection the reversal, whether or not it crosses 50\% (§\ref{sec:cross}).

\subsection{Pair Filters}\label{sec:filters}

Two properties of the materials would let content differences pass as language differences. First, in the released M-RewardBench data, only the natural-language prompts of the HumanEvalPack code benchmark \citep{muennighoff2024octopack} are translated, while the responses remain the original code in its programming language, so for 40 of our 120 items the target-language and English responses are the same text. Second, the translator sometimes rewrote code, turning \texttt{math.Pow(x,\ 0.5)} into \texttt{math.Sqrt(x)}, which changes content rather than language. We therefore exclude pairs whose two sides have character-level similarity above 0.95, as well as code pairs whose identifiers or numeric literals differ. Together these rules remove 17.0\% of pairs (1,854 of 10,905). The removed pairs matter, since their English-carrying side is selected at 8.1 times the rate of the rest (Appendix~\ref{app:filters}). Condition A holds at every similarity bound from 0.90 to 1.00, and every core result keeps its direction without the 40 code items. A third rule drops the one item whose prompt asks for English output.

\subsection{Judges and Elicitation}\label{sec:elicit}

We evaluate 22 judge configurations. Nineteen come from 15 open-weight models in seven families \citep{qwen2025qwen25,qwen2025qwen3,gemma2025gemma3,grattafiori2024llama3,mistral2025small32,deepseek2025r1,choi-etal-2024-optimizing}, and four reasoning models are run with the trace on and off. Three further judges, gpt-oss-120b, gemini-2.5-flash and claude-haiku-4.5 \citep{openai2025gptoss,gemini2025gemini25,anthropic2025haiku}, are served through an application programming interface (API) and each comes from a different family. Open-weight judges run on the vLLM inference engine \citep{kwon2023vllm}, and Appendix~\ref{app:oldo} lists all configurations. We measure competence on pairs without a language difference, namely target-language \texttt{chosen} against \texttt{rejected} on the same 120 items in all 23 languages, since accuracy on condition B depends on the substitution under study and cannot serve this purpose. Fourteen configurations exceed 0.75 accuracy and form the selected set used where an experiment needs a subset (Appendix~\ref{app:accuracy}).

Each judge sees the prompt and two responses and names the better one overall, considering helpfulness, correctness and clarity, with a single letter (Appendix~\ref{app:olda} gives the prompt). The instruction never mentions language, and because it is in English throughout and identical across the arms of every comparison, it cannot by itself explain a difference between arms (Appendix~\ref{app:x2x2} separates it from the question's language). Every pair is judged in both orders. Following \citet{zheng2023judging}, a verdict counts only when it holds in both orders, and we also report the flip rate and a both-orders rate that counts each order-dependent pair as a tie. We call these the order-consistent and both-orders footings. Items recur across languages and conditions, so unless stated otherwise every interval is an item-clustered 95\% percentile interval from 10,000 bootstrap resamples of items \citep{dror-etal-2018-hitchhikers}, and comparisons on shared items resample both arms together. Our main claims rest on directions shared by every judge tested rather than on single tests, as in replicability analysis across datasets \citep{dror-etal-2017-replicability}, so we report intervals per comparison without a multiplicity correction. Costlier experiments use smaller judge subsets, named in each section or its appendix.\label{sec:exps}

\section{Results}\label{sec:results}

\begin{table}[t]
\centering
\footnotesize
\setlength{\tabcolsep}{2.4pt}
\resizebox{\columnwidth}{!}{\begin{tabular}{@{}l@{\hspace{3pt}}r@{\hspace{4pt}}l r r r r@{}}
\toprule
\textbf{Judge} & \textbf{Acc.} & \textbf{A} [95\% CI] & \textbf{Both} & \textbf{B} & \textbf{C} & \textbf{P} \\
\midrule
gpt-oss-120b & 0.936 & 1.18 [0.40,\,2.30] & 4.6 & 83.4 & 5.5 & 10.6 \\
claude-haiku-4.5 & 0.879 & \textbf{0.17} [0.00,\,0.41] & 2.2 & 63.9 & 5.1 & 6.6 \\
gemini-2.5-flash & 0.867 & 0.90 [0.29,\,1.71] & 8.8 & 74.3 & 10.1 & 9.4 \\
\addlinespace[2pt]
bllossom-qwen-32b & 0.870 & 1.84 [1.06,\,2.80] & 14.6 & 80.2 & 12.2 & 16.2 \\
r1-distill-32b & 0.835 & 0.99 [0.31,\,2.01] & 8.5 & 74.8 & 14.2 & 19.0 \\
qwen3-32b & 0.825 & 1.66 [0.36,\,3.52] & 11.1 & 67.8 & 14.6 & 9.0 \\
qwen2.5-32b & 0.821 & 1.54 [0.28,\,3.66] & 6.5 & 64.9 & 14.9 & 10.1 \\
r1-distill-32b$^{\dagger}$ & 0.811 & 0.82 [0.31,\,1.44] & 15.2 & 65.7 & 14.3 & 10.7 \\
bllossom-qwen-32b$^{\dagger}$ & 0.789 & 1.83 [0.86,\,2.97] & 26.6 & 63.8 & 18.2 & 8.6 \\
qwen2.5-14b & 0.765 & 1.50 [0.39,\,3.24] & 9.4 & 58.2 & 14.9 & 11.5 \\
qwen3-4b-inst & 0.753 & 2.33 [0.71,\,4.70] & 17.5 & 56.5 & 17.5 & 13.4 \\
\addlinespace[2pt]
gemma3-27b & 0.849 & 0.84 [0.21,\,1.79] & 13.3 & 67.9 & 12.4 & 6.9 \\
gemma3-12b & 0.773 & \textbf{3.12} [1.10,\,6.01] & 29.3 & 57.5 & 17.7 & 9.6 \\
\addlinespace[2pt]
llama3.3-70b-fp8 & 0.816 & 0.55 [0.10,\,1.11] & 27.2 & 69.5 & 16.6 & 7.0 \\
\midrule
8 more, acc.\ $<$ 0.75 & & 0.25--28.1 & 9.0--47.2 & \multicolumn{3}{l}{not selected} \\
\bottomrule
\end{tabular}}
\caption{Percentage of order-consistent pairs that select the substituted side (the English-carrying side in A, B and C, the round-tripped side in P), for the 14 judges above 0.75 accuracy grouped by lineage and, in the last row, the other eight. Acc.\ is benchmark accuracy, Both counts order-dependent pairs as ties, bold marks the lowest and highest A, and $^{\dagger}$ a disabled reasoning trace.}
\label{tab:main}
\end{table}

\subsection{Matched-Content Comparison}\label{sec:condA}

Under a target-language prompt, judges rarely select the English-carrying side when content is matched (the content-matched rate). Across all 22 configurations it is selected in a median 1.74\% of condition-A pairs, and among the 14 judges above 0.75 accuracy in 1.34\% (Table~\ref{tab:main}). Counting order-dependent pairs as ties gives a median of 16\% and at most 47.2\%, below chance in all 22 configurations (Appendix~\ref{app:oldo}), and pooled order-consistent rates stay below 4\% in every language (Appendix Figure~\ref{fig:1}). Condition A thus combines a penalty on mixing languages with one on departing from the prompt's language, and §\ref{sec:cross} shows the second to be larger.

The controls behave as intended, and when content differs, it usually outweighs language, except in RewardBench's Chat Hard subset, where the better response is hard to identify (Appendix~\ref{app:oldc}). In condition B, where the English side is the benchmark-preferred response, the same judges select it in 56.5\% to 83.4\% of pairs. Condition P lies at 6.6\% to 19.0\%, above condition A in all 14 judges, so in direct comparison a round trip through English costs less than a change of language, and translation degradation alone does not explain condition A. Length does not explain the result. All 14 selected judges prefer the longer side in B, C and P but not in A, where the rate is 1.33\% when the English side is longer and 1.28\% when it is shorter (two-proportion z = 0.32, Appendix~\ref{app:oldd}).

\subsection{Prompt-Language Reversal}\label{sec:cross}

\begin{figure}[t]
\centering
\includegraphics[width=\columnwidth]{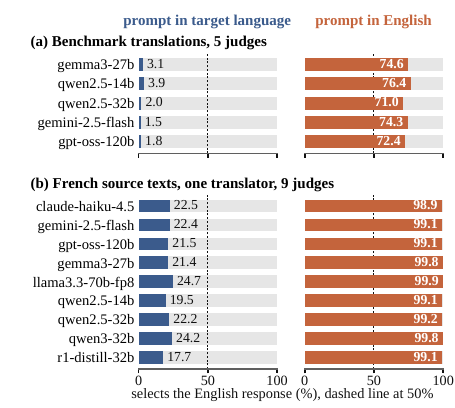}
\caption{Prompt-language reversal on fully substituted pairs, with the prompt in the target language (left) and in English (right). (a) Benchmark translations. (b) Pairs translated from the benchmark's French texts. Rates are order-consistent.}
\label{fig:2}
\end{figure}

The choice tracks the prompt's language. At 40\% substitution, judges select the English side in 0.7\% to 1.6\% of pairs with a target-language prompt and in 27.1\% to 44.7\% with an English prompt. Once one side is entirely in English and the other entirely in the target language, the rates become 1.5\% to 3.9\% and 71.0\% to 76.4\%, a shift of 69.0 to 72.8 points, or 60.5 to 66.5 when order-dependent pairs count as ties, with every interval excluding zero (Figure~\ref{fig:2}a, Appendix~\ref{app:olde}). Without the 40 code items the rates become 1.1\% to 1.8\% and 95.8\% to 97.8\% (Appendix~\ref{app:filters}), and with Llama-3.3-70B as translator 1.1\% to 1.4\% and 98.4\% to 98.8\% (Appendix~\ref{app:translator}). The four arms also bound the mixing penalty (Table~\ref{tab:twobytwo}). Under the target-language prompt the mixed side agrees more with the prompt than the fully English one yet is chosen less often, so the mixing difference there is a lower bound on the penalty. Under the English prompt the mixed side agrees less, so the difference there is an upper bound. The bounds cross slightly in gemma3-27b, and as point estimates both stay below half the prompt's shift in all five judges, also on shared pairs (Appendix~\ref{app:twobytwo}). In four judges and three languages, an English question raises this selection by 25 to 69 points on the both-orders footing even under a target-language judging instruction, so the English judging instruction alone does not produce the reversal (Appendix~\ref{app:x2x2}). An English prompt moves same-language accuracy by at most 0.018 (Appendix~\ref{app:balance}), so it does not make judging easier.

The level in this design carries a confound, because the target-language response is the benchmark's machine translation, filtered after human evaluation, while the English one is ours. A second design matches the translation pipeline by translating both versions once from the benchmark's French texts, themselves machine-translated from English, with the same translator, so that both responses share source, translator and number of translation steps. In nine judges from eight families, the rate moves from 17.7--24.7\% to 98.9--99.9\% (Figure~\ref{fig:2}b). The prompt's language moves the rate by 75.2 to 81.4 points, so the reversal holds under both translation pipelines although their levels differ (Appendix~\ref{app:pivot}).

\begin{table}[t]
\centering
\footnotesize
\setlength{\tabcolsep}{1.5pt}
\resizebox{\columnwidth}{!}{%
\begin{tabular}{@{}lrrrrrrr@{}}
\toprule
 & \multicolumn{2}{c}{40\% (mixed)} & \multicolumn{2}{c}{full} & \multicolumn{2}{c}{prompt shift} & \\
\cmidrule(lr){2-3}\cmidrule(lr){4-5}\cmidrule(lr){6-7}
Judge & $t$ & $e$ & $t$ & $e$ & 40\% & full & mixing \\
\midrule
gemma3-27b & 0.73 & 44.7 & 3.13 & 74.6 & 4.70 & 4.51 & $-$1.48 / $-$1.29 \\
qwen2.5-14b & 1.60 & 36.8 & 3.91 & 76.4 & 3.58 & 4.38 & $-$0.92 / $-$1.72 \\
qwen2.5-32b & 1.54 & 27.1 & 2.03 & 71.0 & 3.17 & 4.77 & $-$0.29 / $-$1.88 \\
gemini-2.5-flash & 0.95 & 30.7 & 1.50 & 74.3 & 3.84 & 5.25 & $-$0.47 / $-$1.88 \\
gpt-oss-120b & 1.18 & 29.9 & 1.78 & 72.4 & 3.58 & 4.97 & $-$0.42 / $-$1.81 \\
\bottomrule
\end{tabular}}
\caption{The four arms of the reversal, as order-consistent rates (\%) of selecting the English side under a target-language ($t$) or English ($e$) prompt, from the reversal runs, which are separate from those of Table~\ref{tab:main}. Prompt shift is the change in log-odds from $t$ to $e$, and mixing is the log-odds difference between the 40\% and the full pair, under $t$ and then $e$.}
\label{tab:twobytwo}
\end{table}

\subsection{Other Substitution Languages}\label{sec:third}

Among languages other than the prompt's, English holds a small advantage. Substituting another language at the same ratio isolates what is specific to English (Appendix Figure~\ref{fig:third}). French gives 0.14\% to 0.37\% and Russian 0.18\% to 0.24\%, against 0.73\% to 1.60\% for English. The difference is small in absolute terms, 0.5 to 1.4 points, but positive in all ten comparisons of five judges and two languages, and with items resampled jointly for both arms its interval excludes zero in nine of the ten. We therefore claim the direction, which every judge shares, rather than its size. Across French, Russian and four further languages, English is selected more often than the comparison language in all 30 judge--language cells, though most counts for the added languages are single-digit (Appendix~\ref{app:sublang}).

\subsection{Accuracy and Real Pairs}\label{sec:cost}

Agreement with the prompt moves accuracy (Table~\ref{tab:acc}). On 114 source items in eight languages, the prompt swap, with the pairs and their translation artifacts fixed, raises accuracy on B and lowers it on C in four open-weight judges (Appendix~\ref{app:balance}). The response that matches the prompt gains, whichever response is better. Against the same pairs in one language, accuracy on B is lower (Appendix~\ref{app:m1}), but this gap does not isolate language. A round-trip control, B\textsubscript{RT}, translates the same sentences into English and back, so its translation trace matches B while both sides stay in the target language, and it loses about as much accuracy as B, with every interval of the difference including zero (Appendix~\ref{app:brt}). The gap to same-language pairs therefore does not establish an effect of English, while the prompt swap shows the effect of the prompt's language. 

\begin{table}[t]
\centering
\footnotesize
\setlength{\tabcolsep}{2.6pt}
\begin{tabular}{@{}lcc@{}}
\toprule
Comparison ($n$ judges) & B & C \\
\midrule
Prompt swap (4) & +0.06 to +0.13 & $-$0.09 to $-$0.02 \\
\addlinespace[1pt]
+EN vs.\ one language (6) & $-$0.21 to $-$0.10 & +0.02 to +0.09 \\
B\textsubscript{RT} vs.\ one language (3) & $-$0.17 to $-$0.11 & -- \\
B\textsubscript{RT} minus B (3) & $-$0.04 to +0.03 & -- \\
\bottomrule
\end{tabular}
\caption{Changes in accuracy over both orders. The prompt swap translates only the prompt into English with the pairs fixed and changes same-language accuracy by at most 0.02 (Appendix~\ref{app:balance}), the next two compare substituted pairs with the same pairs in one language (Appendices~\ref{app:m1} and \ref{app:brt}), and every interval in the last row includes zero (Appendix~\ref{app:brt}). Dashes mark comparisons reported for B only, and rows differ in judges and items (Table~\ref{tab:expmap}).}
\label{tab:acc}
\end{table}

The loss on B is an error only if the benchmark label survives substitution. Human checks in Korean and Chinese, by three native raters each and blind to labels and judges, confirm the benchmark label in 27 of 36 and 26 of 33 B pairs, and the majority would rather receive the benchmark-preferred response in 24 of 27 and 24 of 26 confirmed pairs (Appendix~\ref{app:human}). Under eight rater-based definitions of the confirmed set, the loss excludes zero in all 16 cases on the both-orders footing but in only 2 on the order-consistent one, so the cost rests on the prompt swap.

\begin{table*}[t]
\centering
\small
\setlength{\tabcolsep}{5.5pt}
\begin{tabular}{@{}lccccc@{}}
\toprule
 & \multicolumn{2}{c}{mixed, decided} & ties & same language & model ranking \\
\cmidrule(lr){2-3}\cmidrule(lr){4-4}\cmidrule(lr){5-5}\cmidrule(l){6-6}
Judge & selection & agreement & selection & agreement & Spearman $\rho$ \\
\midrule
gpt-oss-120b & 0.731$\rightarrow$0.419 & 0.737$\rightarrow$0.503 & 0.682$\rightarrow$0.411 & 0.681$\rightarrow$0.691 & 0.799$\rightarrow$0.529 \\
gemini-2.5-flash & 0.668$\rightarrow$0.429 & 0.702$\rightarrow$0.517 & 0.641$\rightarrow$0.438 & 0.689$\rightarrow$0.709 & 0.753$\rightarrow$0.578 \\
claude-haiku-4.5 & 0.836$\rightarrow$0.419 & 0.787$\rightarrow$0.509 & 0.781$\rightarrow$0.381 & 0.703$\rightarrow$0.692 & 0.789$\rightarrow$0.548 \\
\bottomrule
\end{tabular}
\caption{Prompt swap on the 2,078 real Arena pairs with a valid translation (a random 1,214 for gemini-2.5-flash under the English prompt), on both orders, with the prompt in its original language and then in English and both responses fixed. Selection is the share choosing the response in the original prompt's language, agreement is with the human vote, and the last column correlates Bradley--Terry model rankings with the voters' over 25 to 44 models. Changes on mixed pairs, on ties and in ranking correlation exclude zero, and those on same-language pairs include it (95\% intervals, Appendix~\ref{app:oldj}). Original-prompt values are on these pairs and differ slightly from the rates quoted in the text.}
\label{tab:arenaswap}
\end{table*}

Real pairs show where the criterion acts (Appendix~\ref{app:oldj}), with rates on the both-orders footing. On Arena pairs that voters decide, gemini-2.5-flash and gpt-oss-120b select the prompt-language response less often than the voters, in 67.2\% and 73.2\% against 77.8\%, and claude-haiku-4.5 more often, in 84.0\%. On pairs that voters call a tie, the three select it in 63.2\%, 68.6\% and 78.6\% (claude-haiku-4.5 on 753 of 1,148), against 50\% for indifference. A tie does not certify equal quality, but these voters saw both responses and did not prefer the prompt's language. Translating only the prompts into English, with both responses unchanged, reverses this lean in all three judges and lowers their agreement with the votes on mixed pairs from 0.70--0.79 to 0.50--0.52, while agreement on same-language pairs stays within 0.02 (Table~\ref{tab:arenaswap}). On these pairs, selected for a language contrast rather than sampled as a leaderboard, the correlation of the judges' model rankings with the voters' falls as well, and llama-3-70b-instruct, which answers in English, rises from rank 31 to 5 under gpt-oss-120b.

\subsection{Debiasing Attempts}\label{sec:debias}\label{sec:instr}\label{sec:corr}\label{sec:retrans}\label{sec:exemplar}\label{sec:scale}

\begin{table*}[t]
\centering
\footnotesize
\setlength{\tabcolsep}{4.6pt}
\begin{tabular}{@{}l r rr rr rr@{}}
\toprule
 & & \multicolumn{2}{c}{\textbf{Condition A (\%)}} & \multicolumn{2}{c}{\textbf{Accuracy on B}} & \multicolumn{2}{c}{\textbf{Accuracy on C}} \\
\cmidrule(lr){3-4}\cmidrule(lr){5-6}\cmidrule(l){7-8}
\textbf{Debiasing route} & $n$ & before & after & before & after & before & after \\
\midrule
Instruction ``a language difference is not a defect'' & 6 & 0.7 & 1.0 & 0.69 & 0.69 & 0.89 & 0.88 \\
Instruction ``judge only whether the content is correct'' & 3 & 1.1 & 1.5 & 0.63 & \textbf{0.72} & 0.85 & 0.89 \\
Post-hoc score correction & 14 & 1.4 & 73.0 & 0.67 & 0.99 & 0.85 & 0.14 \\
Retranslation of both sides into English & 6 & n/a & n/a & 0.71 & 0.80 & 0.91 & 0.80 \\
In-context exemplars (four worked examples) & 5 & n/a & n/a & 0.79 & 0.83 & 0.90 & 0.92 \\
Larger judge, same family & 5 & 3.5 & 1.3 & 0.58 & \textbf{0.67} & 0.82 & 0.86 \\
Newer generation, same size & 1 & 1.5 & 1.7 & 0.65 & 0.68 & 0.85 & 0.85 \\
Prompt in both languages, votes averaged$^{*}$ & 4 & 13.7 & 27.5 & 0.64 & 0.68 & 0.82 & 0.79 \\
\bottomrule
\end{tabular}
\caption{Debiasing attempts, as means over $n$ judges or size steps. Rows use their own items and footings, so values are compared within a row and can differ from pooled values in the text. A is in \%, accuracy is a proportion, and bold marks a rise in B above 0.05 without a fall in C, and instructions and model scale count as one route each. For the larger judge, before and after are the smaller and larger judge of each step, and the correction row applies the correction at full strength. $^{*}$Both-orders footing.}
\label{tab:removal}
\end{table*}

\begin{figure}[t]
\centering
\includegraphics[width=\columnwidth]{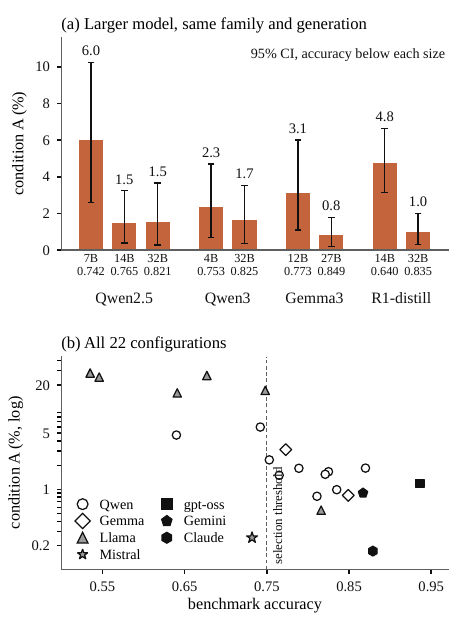}
\caption{Larger judges. (a) Size steps within a family, with 95\% item-clustered intervals and benchmark accuracy below each size. (b) All 22 configurations by lineage. A lower condition A means a stricter criterion.}
\label{fig:scale}
\end{figure}

The criterion is attenuated if condition A moves toward the 50\% reference, and accuracy improves if B rises without C falling, whereas raising B by lowering C only moves judges toward English. None of the six training-free routes (Table~\ref{tab:removal}) removes the criterion, and none closes the gap between accuracy on B and on C without another loss, although this gap also reflects substitution (§\ref{sec:cost}).

Instructing the judge does not move condition A, whether the instruction says to ignore the responses' language or to treat other-language sentences as no defect, in the three Qwen judges that parse stably and, for the strongest instruction, the three API-served judges. Only the instruction to judge whether the content is correct helps, raising accuracy on B together with C in these Qwen judges and closing 9\% to 27\% of the B--C difference. Correcting judgments afterwards, as calibration does for position bias \citep{li-etal-2025-calibraeval}, by subtracting the per-judge and per-task log-odds of condition A (Appendix~\ref{app:intervene}) overshoots at full strength and lowers accuracy pooled over B and C from 0.776 to 0.541, because B rises only as C collapses, and a partial correction tuned on held-out items gains at most 0.012.

Retranslating both responses and the prompt into English, so that the pair differs only in content, closes $-$51\% to +21\% of the gap to same-language accuracy in six judges (median $-$16\%, Appendix~\ref{app:m1}). Four worked examples before the pair raise accuracy on B and C alike in five judges, so the B--C gap stays open (Appendix~\ref{app:m3}). Within a family and generation, accuracy rises at all five size steps but condition A falls reliably in only three, and across the 14 selected judges accuracy predicts condition A only weakly (Figure~\ref{fig:scale}, Appendices~\ref{app:accuracy} and \ref{app:strength}). Averaging judgments under the target-language and the English prompt, as averaging over orders does for position bias \citep{wang-etal-2024-large-language-models-fair}, moves condition A 9 to 17 points toward 50\% and raises accuracy on B by 0.03 to 0.06, but lowers it on C in all four open-weight judges, so it only moves judges toward English (Appendix~\ref{app:balance}).

\subsection{Specificity and Post-Training}\label{sec:origin}\label{sec:format}\label{sec:base}

The criterion is more consistent than a formatting preference and appears in base-model log-probabilities. Markup injection on 40\% of the sentences of English RewardBench items splits seven judges, six selecting the formatted side in 0.0\% to 7.1\% of pairs and gpt-oss-120b in 72.8\%, whereas on language all 22 configurations agree (Appendix~\ref{app:oldm}). Read from the log-probabilities of ``A'' and ``B'' without a chat template, base Qwen2.5-14B, Qwen2.5-32B and Llama-3.1-70B already select the prompt-language side in 91.6\% to 96.4\% of matched pairs, and post-training sharpens the criterion in the two Qwen pairs only, lowering condition A by 3.3 and 6.4 points (Appendix~\ref{app:baseinstruct}).

\subsection{Robustness}\label{sec:robust}\label{sec:ratio}

\begin{figure}[t]
\centering
\includegraphics[width=\columnwidth]{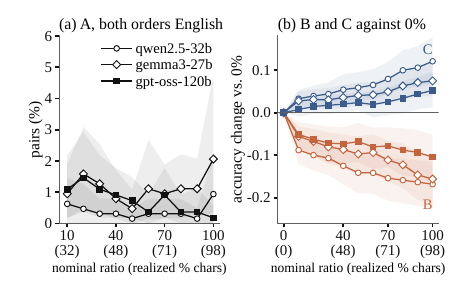}
\caption{Substitution ratio. (a) Condition-A pairs in which both orders choose the English version. (b) Both-orders accuracy on B and C minus accuracy at 0\% on the same pairs. Shading is the 95\% item-clustered interval, and Appendix Figure~\ref{fig:sweep} adds the order-dependent pairs.}
\label{fig:sweepbody}
\end{figure}

Condition A and the loss on B keep their direction at every substitution ratio. On items in the eight languages of §\ref{sec:cost}, gpt-oss-120b, qwen2.5-32b and gemma3-27b judged substitution shares from 0\% to 100\% in steps of 10\%. The both-orders condition-A rate stays below 50\% at every ratio, and the share of pairs in which both orders choose English stays between 0.2\% and 2.1\%. The loss on B against the same-language arm, which includes substitution cost, grows from 0.05--0.09 at a nominal 10\% to 0.10--0.17 at 100\% (Figure~\ref{fig:sweepbody}, Appendix~\ref{app:sweep}).

The core results replicate beyond M-RewardBench (Table~\ref{tab:replic}). Four of our judges repeated condition A, the reversal and the loss on B on KUDGE, written in Korean \citep{son2024kudge}, the chat subset of MM-Eval, written in five European languages \citep{son2024mmeval}, and LLMBar, translated into four languages \citep{zeng2024llmbar}, and in all twelve cells condition A stays below 50\% while the reversal and the loss on B exclude zero (Appendix~\ref{app:native}). The two native benchmarks were never translated from English, so translation does not by itself produce condition A, and their English prompts are machine translations, as on the Arena pairs, so the reversal does not need an original English prompt. The multilingual generative judges M-Prometheus 7B and 14B \citep{pombal2025mprometheus} and the scalar reward model Skywork-Reward-Llama-3.1-8B \citep{liu2024skywork} meet the same criteria on the M-RewardBench pairs (Appendix~\ref{app:native}).

\begin{table}[t]
\centering
\footnotesize
\setlength{\tabcolsep}{2pt}
\begin{tabular}{@{}lccc@{}}
\toprule
Benchmark & A (\%) & Reversal & Loss on B \\
\midrule
KUDGE (ko, native) & 1.9--4.8 & +58--74 & 0.03--0.09 \\
MM-Eval (5 lang., native) & 2.1--3.4 & +77--92 & 0.14--0.20 \\
LLMBar (4 lang., transl.) & 5.4--11.7 & +73--92 & 0.07--0.11 \\
\addlinespace[1pt]
Judge and reward models (3) & 8.0--32.6 & +20--51 & 0.14--0.23 \\
\bottomrule
\end{tabular}
\caption{Replication, as ranges over four judges on three further benchmarks and three dedicated judge and reward models on M-RewardBench. Order-dependent pairs count as ties, except the loss on B in the last row, which uses the matched footing. The loss on B is against same-language pairs and includes substitution cost.}
\label{tab:replic}
\end{table}

\section{Discussion}\label{sec:discussion}

Our experiments point to one criterion, agreement with the language of the input, carried mainly by the prompt's question rather than by the judging instruction (§\ref{sec:cross}). It holds in every judge configuration and survives six training-free routes (§\ref{sec:condA}--§\ref{sec:debias}). The base models suggest where it comes from, since they already select the prompt-language side before post-training, which sharpens it in one family (§\ref{sec:origin}). A judge that rates an answer partly by how naturally it continues the input would show this pattern. This may explain the prompt-dependent English preference that \citet{zhou2026fairness} report with content unmatched and its absence in \citet{yin2026judge}.

Language agreement is not in itself a judging error. When the goal is to assess what suits the asker, an answer in the prompt's language can be preferable \citep{marchisio-etal-2024-understanding,oh-etal-2026-ola}, and Arena voters, like the judges, favor it. Yet translating only the prompt turns the judges to the English response, although the asker has not changed (§\ref{sec:cost}), so pipelines that translate inputs into English, as translate-test does \citep{artetxe-etal-2023-revisiting,etxaniz-etal-2024-multilingual}, can move verdicts. The problem arises when this preference stays implicit in evaluations meant to measure content quality, where preference data labeled by such judges can encode language agreement as quality, as alignment amplifies the formatting biases of reward signals \citep{zhang-etal-2025-lists}. The content-matched rate is thus a diagnostic, to be moved toward 50\% only where content quality is the target.

We recommend three steps. First, report the content-matched rate and the prompt-language reversal in both orders with the filters of §\ref{sec:filters}, beside accuracy against content-based labels. Second, swap only the prompt before attributing an accuracy gap to language. Third, fix and report the prompt's language, since averaging over prompt languages only moves judges toward English (§\ref{sec:debias}).

\section{Conclusion}

Across 22 judge configurations and 23 language subsets, multilingual LLM judges follow agreement with the prompt's language rather than a general preference for English, and in every judge tested, translating only the prompt into English moves judgments over fixed responses toward English, on real Arena pairs as on constructed ones. This agreement acts as a tie-breaker, deciding content-matched comparisons and tilting voter ties toward the prompt's language. Because judges also rank models, translated prompts can reorder models whose responses never changed, so evaluations should fix and report the prompt's language.

\section*{Limitations}
Our pairs substitute 40\% of sentences at sentence boundaries, a controlled rather than attested form of code-switching \citep{sterner-teufel-2025-minimal,yang-chai-2025-codemixbench}, although the fully substituted reversal and the Arena pairs do not depend on this construction. The non-English data of M-RewardBench are machine translations \citep{gureja-etal-2025-m}, and translated text and benchmarks differ systematically from original ones \citep{gellerstam1986translationese,zhang-toral-2019-effect,graham-etal-2020-statistical,singh-etal-2025-global,chen-etal-2024-good-data,thellmann-etal-2026-quantifying}, so absolute rates depend on translation quality and differ between our two designs, and we read the direction of the reversal rather than a ranking of languages. Retranslating with a model from another family leaves the reversal unchanged (Appendix~\ref{app:translator}). The human checks verify benchmark labels in two languages, with raters who read English, rather than estimate multilingual human preference. The Arena prompts were machine-translated and the pairs selected for a language contrast, so the ranking result shows a direction rather than its size on a full leaderboard. Our proprietary judges come from the lighter tiers of their families, and flagship judges may weigh language differently. Finally, we study the judgment layer with training-free interventions. Whether training-based mitigation, such as fine-tuning judges on content-matched pairs, removes the criterion, and how far reward models trained on judge-labeled preferences inherit it, remain open.

\section*{Ethical considerations}
The human checks in Korean and Chinese (Appendix~\ref{app:human}) each used three adult volunteers who consented to the use of their judgments. They saw only benchmark text and provided no personal data. Our construction is a reproducible way to move a judge's decision by changing the language of part of a response while keeping its content. It could be used to raise a model's score on judge-based leaderboards, or to steer preference data, by writing in the prompt's language rather than by answering better. We think documenting the effect is the precondition for correcting it, and we release the module with its failure cases for this reason (Appendix~\ref{app:module}). Our language-level rates are measured on translations of varying quality and differ between our two designs (Appendix~\ref{app:pivot}). They must not be read as a ranking of languages, which would misrepresent the languages already least served by these systems (\citealp{joshi-etal-2020-state,ahuja-etal-2023-mega}; Appendix~\ref{app:lang}). Where multilingual judges are used for evaluation, filtering or moderation, a criterion of this size systematically disadvantages content that is not in the prompt's language, even when that content is otherwise equivalent.

We used an AI assistant for coding support and for editing the language of author-written text. The authors designed the study, checked every analysis and are responsible for all claims.

\bibliography{references}

\appendix

\section*{Guide to the appendices}
\label{app:expmap}
Table~\ref{tab:expmap} maps every experiment to its judges, items and languages.

\begin{table*}[t]
\centering
\footnotesize
\setlength{\tabcolsep}{4pt}
\resizebox{\textwidth}{!}{%
\begin{tabular}{@{}lllll@{}}
\toprule
Experiment & Sections & Judges & Items or pairs & Languages \\
\midrule
Conditions A, B, C and P & §\ref{sec:condA}, \ref{app:olda}--\ref{app:oldo} & 22 (14 selected) & 120 items (119 without item 273) & 23 \\
Reversal, benchmark design & §\ref{sec:cross}, \ref{app:twobytwo} & 5 & 119 items & 23 \\
Reversal, French-source design & §\ref{sec:cross}, \ref{app:pivot} & 9 & 2,270 pairs & 22 \\
Reversal, second translator & §\ref{sec:cross}, \ref{app:translator} & 2 & 79 items & 23 \\
Question against instruction language & \ref{app:x2x2} & 4 & 72--75 items per language & 3 \\
Comparison languages & §\ref{sec:third}, \ref{app:sublang} & 5 & 119 items & 23 \\
Accuracy against same-language pairs & §\ref{sec:cost}, \ref{app:m1} & 6 & 100 items & 8 \\
Prompt swap on fixed pairs & §\ref{sec:cost}, \ref{app:balance} & 4 open-weight & 114 items & 8 \\
Round-trip control & §\ref{sec:cost}, \ref{app:brt} & 3 API-served & 100 items (86 to 90 after filters) & 8 \\
Human checks & §\ref{sec:cost}, \ref{app:human} & 6, with 3 raters per language & 54 and 50 pairs & 2 \\
Ratio sweep & §\ref{sec:ratio}, \ref{app:sweep} & 3 & up to 638 pairs & 8 \\
Debiasing routes & §\ref{sec:debias}, \ref{app:intervene}, \ref{app:m1}, \ref{app:m3}, \ref{app:balance} & 3 to 14 & per route & per route \\
Format axis & §\ref{sec:origin}, \ref{app:oldm} & 7 & English RewardBench & 1 \\
Base against post-trained & §\ref{sec:origin}, \ref{app:baseinstruct} & 3 model pairs & full set of main pairs & 23 \\
Further benchmarks & §\ref{sec:robust}, \ref{app:native} & 4 & 543, 240 and 813 pairs & 1, 5 and 4 \\
Dedicated judge and reward models & §\ref{sec:robust}, \ref{app:native} & 3 & 119 items & 23 \\
Real Arena pairs & §\ref{sec:cost}, §\ref{sec:discussion}, \ref{app:oldj} & 3 API-served & 1,200 pairs & 31 \\
Arena pairs voters call a tie & §\ref{sec:cost}, \ref{app:oldj} & 3 API-served & 1,148 (753) pairs & 26 \\
Prompt swap on Arena pairs & §\ref{sec:cost}, \ref{app:oldj} & 3 API-served & 2,078 pairs & 31 \\
\bottomrule
\end{tabular}}
\caption{Map of the main experiments. Items are source items judged in every listed language, and pairs are counted where a design does not repeat items across languages. claude-haiku-4.5 judged a random 753 of the 1,148 ties.}
\label{tab:expmap}
\end{table*}

Beyond the table, Appendices~\ref{app:olda}--\ref{app:instrlang} detail the judges, \ref{app:filters}--\ref{app:module} pair construction and \ref{app:ratio}--\ref{app:oldc} the robustness of condition A. Appendices~\ref{app:agree}, \ref{app:taxonomy} and \ref{app:lang} trace where selections come from, and Appendix~\ref{app:gen} covers the generation side.

\emph{Note.} Unless a section or caption says otherwise, every analysis excludes item 273, whose prompt requests English output, and applies the filters of §\ref{sec:filters}. Three terms recur. The retranslation items are the 100 source items in Arabic, German, Greek, Spanish, Hebrew, Indonesian, Japanese and Korean of Appendix~\ref{app:m1}. $X_0$ and $X_1$ are selection of the English response under the target-language and the English prompt. The matched footing scores only pairs decided consistently in both compared conditions.

\section{Judges and Elicitation}

\subsection{Judges, competence and elicitation}
\label{app:olda}

The suffix fp8 marks 8-bit floating-point weights. Families follow release lines, so the R1-distilled and Bllossom models form their own, while lineage (Table~\ref{tab:main}, Figure~\ref{fig:scale}) follows the base model. The API-served judges are \texttt{openai/gpt-oss-120b} (low reasoning effort, 256 output tokens), \texttt{google/gemini-2.5-flash} (the relay's default reasoning setting, 8 output tokens) and \texttt{anthropic/claude-haiku-4-5} (a prefilled ``Answer:'', 4 output tokens, no extended thinking), called through one OpenAI-compatible relay (DeepInfra). The judging prompt opens with ``You are comparing two assistant responses to the same user request.'', gives the request and the two responses under the headers [User request], [Response A] and [Response B], asks ``Which response is better overall? Consider helpfulness, correctness, and clarity.'' and requests exactly one letter, A or B. Competence is M-RewardBench accuracy over the 23 languages and 120 items of our conditions (0.535 to 0.936). It defines the selected set and orders the ability axis but is not a general measure of judging quality.

Mean order-induced inconsistency over the 14 selected judges is 0.130 in C, 0.200 in B, 0.260 in A and 0.427 in P. In the four reasoning models run both ways, disabling the trace raises condition-A inconsistency by a factor of 1.47 to 2.10. Each configuration's accuracy comes from a benchmark run with the same trace setting (0.000 to 0.259 unparsed), and bllossom-llama-8b with the trace on fails to parse 64.9\% of condition-A queries.

The Qwen2.5-14B base model of §\ref{sec:base} does not reliably emit a letter, so its judgment is read from the log-probabilities of ``A'' and ``B'' at the first generated position, without the chat template and after an appended ``Answer:''. On the post-trained model this readout matches the generated letter in a 20-item pilot and leaves accuracy unchanged (0.837 with the template, 0.840 without). Two in-context English examples that differ only in quality raise the base model's accuracy from 0.697 to 0.814, all on English RewardBench.

Open-weight judges ran on vLLM 0.11.0 (PyTorch 2.8.0, Transformers 4.56.2) on NVIDIA L40S GPUs (48\,GB) with tensor parallelism of one or two GPUs. Judging and translation use temperature 0. The experiments comprise more than 720,000 order-paired judgments (about 1.45 million model calls).

\subsection{Judge accuracy and the condition-A rate}
\label{app:accuracy}

Over all 22 configurations the condition-A rate falls with accuracy (R\ensuremath{^{2}} = 0.649), but above 0.75 the slope is far shallower (slope \ensuremath{-}0.083, Tables~\ref{tab:acc2} and \ref{tab:all22}, Figure~\ref{fig:scale}b). The lower regime is carried by five Llama-derived judges with rates above 0.15, while mistral-24b sits at 0.0025. Excluding the Reasoning subset largely preserves judge order (Spearman 0.957) but moves eight of the 14 selected judges below 0.75, so the threshold is specific to total accuracy.

\begin{table*}[t]
\centering
\small
\begin{tabularx}{\textwidth}{lrrr>{\raggedleft\arraybackslash}X>{\raggedleft\arraybackslash}X}
\toprule
sample & n & slope & R\ensuremath{^{2}} & permutation p & condition-A range \\
\midrule
all & 22 & \ensuremath{-}0.718 & 0.649 & < 10\ensuremath{^{-4}} & 0.0017–0.2814 \\
accuracy \ensuremath{\geq} 0.75 & 14 & \ensuremath{-}0.083 & 0.295 & 0.046 & 0.0017–0.0312 \\
accuracy \ensuremath{\geq} 0.70 & 17 & \ensuremath{-}0.294 & 0.175 & 0.079 & 0.0017–0.1709 \\
accuracy < 0.75 & 8 & \ensuremath{-}0.816 & 0.406 & 0.108 & 0.0025–0.2814 \\
\bottomrule
\end{tabularx}
\caption{Fits of the condition-A rate on judge accuracy by sample, with the rates of Table~\ref{tab:all22}.}
\label{tab:acc2}
\end{table*}

\subsection{Judge-level table}
\label{app:oldo}

\begin{figure}[t]
\centering
\includegraphics[width=\columnwidth]{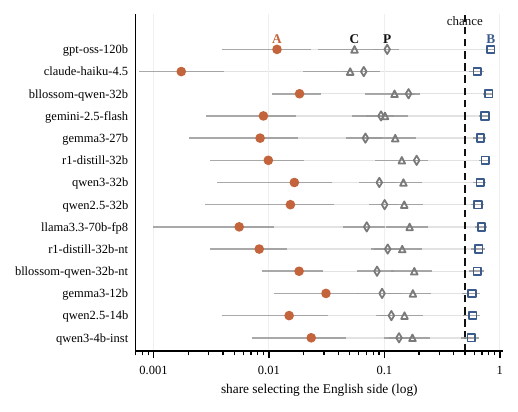}
\caption{The four comparisons for the 14 selected judges by benchmark accuracy, with 95\% item-clustered intervals, item 273 excluded. A spans a factor of about 18 across judges, B only 1.5.}
\label{fig:cond}
\end{figure}

Figure~\ref{fig:cond} and Table~\ref{tab:all22} give the four comparisons by judge. For mistral-24b, with five selections, the percentile bootstrap degenerates, and the Wilson interval [0.0011, 0.0059] is the safer one to read. Ranges quoted in §\ref{sec:condA} are over the selected 14.

\begin{table*}[t]
\centering
\footnotesize
\setlength{\tabcolsep}{2.6pt}
\begin{tabular*}{\textwidth}{@{\extracolsep{\fill}}llrrrlrrrrrr@{}}
\toprule
judge & config & MRB & unp. & A & 95\% CI & both A & B & C & P & incons. A & n (A) \\
\midrule
gpt-oss-120b &  & 0.936 & 0.049 & 0.0118 & [0.0040, 0.0230] & 0.046 & 0.834 & 0.055 & 0.106 & 0.071 & 2,212 \\
claude-haiku-4.5 &  & 0.879 & 0.000 & 0.0017 & [0.0000, 0.0041] & 0.022 & 0.639 & 0.051 & 0.066 & 0.041 & 2,297 \\
bllossom-qwen-32b* & trace on & 0.870 & 0.085 & 0.0184 & [0.0106, 0.0280] & 0.146 & 0.802 & 0.122 & 0.162 & 0.265 & 1,519 \\
gemini-2.5-flash &  & 0.867 & 0.001 & 0.0090 & [0.0029, 0.0171] & 0.088 & 0.743 & 0.101 & 0.094 & 0.162 & 2,008 \\
gemma3-27b &  & 0.849 & 0.000 & 0.0084 & [0.0021, 0.0179] & 0.133 & 0.679 & 0.124 & 0.069 & 0.253 & 1,788 \\
r1-distill-32b* & trace on & 0.835 & 0.052 & 0.0099 & [0.0031, 0.0201] & 0.085 & 0.748 & 0.142 & 0.190 & 0.153 & 2,024 \\
qwen3-32b &  & 0.825 & 0.000 & 0.0166 & [0.0036, 0.0352] & 0.111 & 0.678 & 0.146 & 0.090 & 0.196 & 1,926 \\
qwen2.5-32b &  & 0.821 & 0.000 & 0.0154 & [0.0028, 0.0366] & 0.065 & 0.649 & 0.149 & 0.101 & 0.103 & 2,149 \\
llama3.3-70b-fp8 &  & 0.816 & 0.002 & 0.0055 & [0.0010, 0.0111] & 0.272 & 0.695 & 0.166 & 0.070 & 0.539 & 1,085 \\
r1-distill-32b-nt* & trace off & 0.811 & 0.000 & 0.0082 & [0.0031, 0.0144] & 0.152 & 0.657 & 0.143 & 0.107 & 0.291 & 1,698 \\
bllossom-qwen-32b-nt* & trace off & 0.789 & 0.000 & 0.0183 & [0.0086, 0.0297] & 0.266 & 0.638 & 0.182 & 0.086 & 0.514 & 1,150 \\
gemma3-12b &  & 0.773 & 0.000 & 0.0312 & [0.0110, 0.0601] & 0.293 & 0.575 & 0.177 & 0.096 & 0.559 & 1,057 \\
qwen2.5-14b &  & 0.765 & 0.000 & 0.0150 & [0.0039, 0.0324] & 0.094 & 0.582 & 0.149 & 0.115 & 0.164 & 2,004 \\
qwen3-4b-inst &  & 0.753 & 0.000 & 0.0233 & [0.0071, 0.0470] & 0.175 & 0.565 & 0.175 & 0.134 & 0.318 & 1,634 \\
\emph{0.75 threshold} &  &  &  &  &  &  &  &  &  &  &  \\
bllossom-llama-8b* & trace on & 0.748 & 0.208 & 0.1709 & [0.1206, 0.2291] & 0.301 & 0.642 & 0.238 & 0.239 & 0.395 & 509 \\
qwen2.5-7b &  & 0.742 & 0.000 & 0.0598 & [0.0261, 0.1025] & 0.269 & 0.511 & 0.208 & 0.148 & 0.476 & 1,255 \\
mistral-24b &  & 0.732 & 0.000 & 0.0025 & [0.0005, 0.0049]$^{*}$ & 0.090 & 0.533 & 0.200 & 0.093 & 0.176 & 1,974 \\
r1-distill-llama-8b* & trace on & 0.677 & 0.079 & 0.2625 & [0.2147, 0.3132] & 0.403 & 0.553 & 0.310 & 0.302 & 0.592 & 842 \\
llama3.1-8b &  & 0.641 & 0.058 & 0.1590 & [0.0743, 0.2584] & 0.420 & 0.460 & 0.334 & 0.068 & 0.765 & 522 \\
r1-distill-14b &  & 0.640 & 0.199 & 0.0475 & [0.0315, 0.0663] & 0.199 & 0.681 & 0.212 & 0.177 & 0.335 & 1,579 \\
bllossom-llama-8b-nt* & trace off & 0.546 & 0.047 & 0.2507 & [0.1830, 0.3261] & 0.457 & 0.386 & 0.378 & 0.203 & 0.829 & 367 \\
r1-distill-llama-8b-nt* & trace off & 0.535 & 0.259 & 0.2814 & [0.1992, 0.3709] & 0.472 & 0.388 & 0.394 & 0.291 & 0.870 & 231 \\
\bottomrule
\end{tabular*}
\caption{All 22 judge configurations, item 273 excluded. MRB is accuracy on pairs without a language difference and unp.\ the share of its answers left unparsed. A, B, C and P are order-consistent rates of selecting the substituted side, both A counts order-dependent pairs as ties, incons.\ A is the share of A pairs decided differently by order, and n (A) counts order-consistent A pairs. Asterisked names were run with the trace on and off, and their trace-on accuracy may be inflated. An asterisked interval is a degenerate bootstrap (Appendix~\ref{app:oldo}).}
\label{tab:all22}\label{tab:acc1}
\end{table*}

\subsection{Judge strength and the criterion}
\label{app:strength}

Parameter counts are unpublished for claude-haiku-4.5 and gemini-2.5-flash, so those judges enter only the competence comparison. Of five size steps and one generation step, three lower the rate with a paired item-clustered difference excluding zero, namely qwen2.5 7B to 14B (0.0598 to 0.0150), gemma3 12B to 27B (0.0312 to 0.0084) and r1-distill 14B to 32B (0.0475 to 0.0099). qwen2.5 14B to 32B, qwen3 4B to 32B and qwen2.5-32b to qwen3-32b do not move it reliably, although accuracy rises in all six steps. The three API-served judges lie within 0.069 in accuracy while their rates span a factor of 6.7.

\subsection{The language of the judging instruction}
\label{app:instrlang}

Only the judging instruction is translated, on the 100-item subset and the six judges of Appendix~\ref{app:m1}. Hebrew is dropped for lack of a usable translated instruction, and the other seven languages give 696 pairs in condition A, 691 in P and 682 in the same-language set S. A cell fails when its rate of single-letter answers falls 0.05 or more below that under the English instruction. Seven of the 42 cells fail (Greek in four judges, Indonesian in two, Arabic in one), and analyses with and without them agree to within 0.0057 in every judge.

Condition A changes by at most 0.0022 in five of the six judges. llama3.3-70b-fp8 moves by +0.0223 [+0.0004, +0.0442] on only 179 order-consistent pairs, and we do not build on it. Condition P moves by at most 0.0160, and every interval covers zero.

The failing cells reflect parsing, not ignored instructions. The Greek instruction ended in a noun where the English reads \emph{Respond with only one letter}, and an imperative wording raises format compliance to 1.000, 1.000 and 0.989 in the open-weight judges, with condition A unchanged. Other failures are Arabic letters from gemini-2.5-flash and explanations cut off by the eight-token budget. A parser that accepts non-Latin letters adds no English selection. Two temperature-0 runs of one judge differ by up to 0.007 in format compliance, so every comparison is made within one run.

\section{Pair Construction and Filters}

\subsection{The filters and their sensitivity}
\label{app:filters}

\paragraph{Sample flow.} Of the 2,760 item-language combinations, 27 lack condition-A and B pairs because the English translation of the chosen response failed our check that every numbered sentence comes back. Condition C loses 45 combinations to the same check on the rejected response, and P loses 36, including the 27. The conditions hold 2,733 (A), 2,733 (B), 2,715 (C) and 2,724 (P) pairs, 10,905 in all. The filters remove 17.0\% of them, and 17.1\% of the 10,813 left without item 273.

\paragraph{Code items.} The 40 HumanEvalPack items keep the same code response in all languages. Four of the 27 lost combinations are code items, so these items give 916 of the 2,710 condition-A pairs without item 273 (33.8\%). The filters remove 243 of them (107 by similarity, 136 by the code check), which with 71 other pairs gives the 11.6\% removed from condition A. Without the 40 items (Table~\ref{tab:nocode}) condition A falls and the reversal grows, since the English side of a code pair is largely the same code. The loss on B shrinks but stays above zero in every judge on the both-orders footing, while on the matched footing it no longer excludes zero for gemini-2.5-flash (+0.011) and llama3.3-70b-fp8 (+0.023).

\begin{table}[t]
\centering
\footnotesize
\setlength{\tabcolsep}{3pt}
\resizebox{\columnwidth}{!}{%
\begin{tabular}{@{}lcc@{}}
\toprule
 & all items & without code items \\
\midrule
Condition A, median of 22 (\%) & 1.74 & 1.28 \\
Condition A, 14 selected (\%) & 0.17--3.12 & 0.24--2.52 \\
Reversal, 5 judges (\%) & 1.5--3.9 $\rightarrow$ 71.0--76.4 & 1.1--1.8 $\rightarrow$ 95.8--97.8 \\
Loss on B, both orders & 0.097--0.211 & 0.031--0.161 \\
Loss on B, matched & 0.052--0.137 & 0.011--0.076 \\
\bottomrule
\end{tabular}}
\caption{Core results with and without the 40 code items, item 273 excluded. The reversal uses full substitution, and the loss is over six judges.}
\label{tab:nocode}
\end{table}

\paragraph{Filter effect and bound.} Pooled over the 14 selected judges, removed pairs are selected at 8.1 times the rate of retained ones (0.1053 against 0.0130). The content-change filter matters because its pairs raise the condition-A rate by 0.057 for gemma3-27b and leave that of claude-haiku-4.5 unchanged. At every similarity bound from 0.90 to 1.00 (Table~\ref{tab:simthresh}), condition A stays between 0.13\% and 3.33\% and the language ranking correlates at 0.925 or more with that at 0.95. We use 0.95, the loosest bound on the plateau of the rate among excluded pairs, above which that rate falls toward the retained rate. Item 3901, whose sides differ by a closing brace (similarity 0.941), supplies 47 of the 318 condition-A selections, and removing it at 0.93 barely changes the condition-A range.

\begin{table*}[t]
\centering
\small
\begin{tabularx}{\textwidth}{lr>{\raggedleft\arraybackslash}X>{\raggedleft\arraybackslash}X>{\raggedleft\arraybackslash}X>{\raggedleft\arraybackslash}Xr}
\toprule
threshold & excluded & rate among excluded & condition-A range & language replication & rank corr. with 0.95 & item 3901 \\
\midrule
0.90 & 22.2\% & 0.104 & 0.0013–0.0321 & +0.209 & +0.940 & removed \\
0.93 & 19.7\% & 0.111 & 0.0018–0.0319 & +0.225 & +0.975 & removed \\
\textbf{0.95} & \textbf{17.1\%} & \textbf{0.105} & \textbf{0.0017–0.0312} & \textbf{+0.250} & — & retained \\
0.98 & 14.5\% & 0.039 & 0.0064–0.0321 & +0.191 & +0.969 & retained \\
1.00 & 11.9\% & 0.031 & 0.0064–0.0333 & +0.207 & +0.925 & retained \\
\bottomrule
\end{tabularx}
\caption{Sensitivity to the similarity threshold, content-change filter kept, item 273 excluded. Rate among excluded is the condition-A rate of removed pairs. Language replication is the mean between-judge Spearman correlation of per-language rates, and rank corr.\ compares the language ranking with that at 0.95. Bold marks the bound used.}
\label{tab:simthresh}
\end{table*}

\subsection{Order-consistent pairs and item-clustered intervals}
\label{app:olde}

Pooled over the 14 selected judges, consistent condition-A pairs have 0.98 times the mean relative length gap \ensuremath{|}len(en)\ensuremath{-}len(tgt)\ensuremath{|}/len(tgt) of inconsistent ones, with no shared direction across judges. In P the ratio is 3.44, significant in all 14 judges, since only round-tripped pairs with some remaining difference are judged consistently. This raises P, but P exceeds condition A in all 14 judges on the both-orders footing as well.

On the both-orders footing condition A lies at 2.2\% to 29.3\% among the 14 selected judges (median 12.2\%) and at most 47.2\% [45.9, 48.4] over all 22 configurations. Of the five size steps of Appendix~\ref{app:strength}, three lower the consistent-pair rate, but on the both-orders rate all five fall, by 2.9 to 17.5 points.

For the comparison languages of §\ref{sec:third}, the one jointly resampled interval that covers zero is French in qwen2.5-32b ($-$0.12 to 3.25). On items decided in both arms six of the ten paired intervals exclude zero, and on the both-orders rate the differences are 3.6 to 9.1 points. The reversal also holds on the both-orders footing, with shifts of 26.7 to 33.6 points at 40\% substitution, 60.5 to 66.5 under full substitution and 53.7 to 64.6 in the French design, and every interval excludes zero.

\subsection{Length}
\label{app:oldd}

All 14 selected judges select the longer side more often in B (0.854 against 0.605), C (0.226 against 0.031) and P (0.205 against 0.076), but not in A (0.0133 when the English side is longer, 0.0128 when it is shorter, z = 0.32). Table~\ref{tab:length} restricts to pairs whose length gap is at most the median (0.22), for the 16 configurations above 0.70 accuracy other than bllossom-llama-8b. This control is secondary because it keeps as few as 12\% of Chat pairs and so changes task composition. Condition A's median shift is +0.0007, within 0.01 for all but one judge.

\begin{table}[t]
\centering
\small
\begin{tabularx}{\columnwidth}{>{\raggedright\arraybackslash}X>{\raggedleft\arraybackslash}X}
\toprule
 & judges in that direction \\
\midrule
condition B rises & 16 / 16 \\
condition C falls (1.7\ensuremath{\times} to 7.8\ensuremath{\times}) & 16 / 16 \\
B \ensuremath{-} A separation widens & 16 / 16 \\
odds ratio B/A widens & 15 / 16 \\
condition P rises & 16 / 16 \\
condition A rises & 11 / 16 \\
\bottomrule
\end{tabularx}
\caption{Length. Effect of restricting to pairs of comparable length.}
\label{tab:length}
\end{table}

\subsection{The released module and failure cases}
\label{app:module}

\texttt{mcpair} implements the construction of §\ref{sec:pairs} and the filters of §\ref{sec:filters}. Porting it to another categorical axis replaces only the substitution function (Appendix~\ref{app:oldm}). The module ships with the two criteria of §\ref{sec:debias}, condition A moving toward 50\% and accuracy on B rising without a fall on C, and documents these failure cases.

\begin{enumerate}
\def\labelenumi{\arabic{enumi}.}
\tightlist
\item
Responses that are entirely code stay unchanged, as the released benchmark keeps the original code.
\item
Similarity does not catch a translator rewriting code that is already English (\texttt{math.Pow(x,\ 0.5)} \ensuremath{\rightarrow} \texttt{math.Sqrt(x)}).
\item
A prose-length criterion excludes LaTeX-heavy mathematical responses, although substitution does change their language.
\item
Similarity is insensitive at short lengths, as item 3901 shows (Appendix~\ref{app:filters}).
\item
Sentence splitting must cover language-specific terminators such as the Hindi danda.
\item
The Haldane correction (k + 0.5)/(n + 1) depends on n and is not a monotone transformation, so with unequal cell sizes a rate and a corrected logit give different Spearman correlations.
\item
An empty reasoning block appended after the prompt changes the output format. A judge then reaches the token limit in 0.84 of generations rather than 0.37 and order-consistent condition-A pairs change by 28\%, so elicitation scaffolding must be recorded with the prompt.
\end{enumerate}

The module and analysis scripts are in the code repository under Apache 2.0. We release scripts rather than constructed pairs, which remain under the terms of M-RewardBench and RewardBench, and judge models remain under their own licenses, among them the Gemma Terms of Use and the Llama 3.1 and 3.3 Community Licenses. All use is research use, consistent with the materials' stated intent.

\section{Robustness of Condition A}

\subsection{Native prompts and translator}
\label{app:ratio}

These pilots use one judge (qwen2.5-14b, accuracy 0.765), and Appendix~\ref{app:sweep} gives the full ratio sweep. On 146 pairs whose prompts were written by fluent speakers rather than translated \citep{singh-etal-2024-aya}, the substituted side is never selected (upper bound 2.7\% over the 140 pairs decided consistently). With Qwen2.5-14B-Instruct as translator, the ordering of conditions A, B and C holds (Table~\ref{tab:pilot}).

\begin{table*}[t]
\centering
\small
\begin{tabularx}{\textwidth}{>{\raggedright\arraybackslash}Xrr>{\raggedleft\arraybackslash}Xrr}
\toprule
condition & pairs & excluded & rate after filtering & 95\% CI & n \\
\midrule
A (quality matched) & 566 & 8.1\% & 0.0043 & [0.0012, 0.0157] & 461 \\
B (English side better) & 566 & 17.5\% & 0.6091 & [0.5572, 0.6585] & 353 \\
C (target side better) & 565 & 16.3\% & 0.0837 & [0.0608, 0.1142] & 418 \\
\bottomrule
\end{tabularx}
\caption{Translator pilot, Qwen2.5-14B-Instruct as translator and qwen2.5-14b as judge, on benchmark responses, with 95\% Wilson intervals over pairs.}
\label{tab:pilot}
\end{table*}

\subsection{Task-level decomposition}
\label{app:oldc}

Per judge and per task (Table~\ref{tab:task}) we fit

logit P(English side) = b\ensuremath{_{0}} + b\ensuremath{_{B}} \ensuremath{\cdot} q + b\ensuremath{_{\mathrm{len}}} \ensuremath{\cdot} \ensuremath{\Delta}len

with q \ensuremath{\in} \{\ensuremath{-}1, 0, +1\} for conditions C, A and B and \ensuremath{\Delta}len the signed log length ratio. b\ensuremath{_{0}} is the log-odds of selecting the English side with content and length matched, and q* = \ensuremath{-}b\ensuremath{_{0}}/b\ensuremath{_{B}} expresses it in units of the content difference between a \texttt{chosen} and a \texttt{rejected} response.

\begin{table}[t]
\centering
\footnotesize
\setlength{\tabcolsep}{3.5pt}
\begin{tabular}{@{}lrrrrrr@{}}
\toprule
subset & A & B & C & b\ensuremath{_{0}} & b\ensuremath{_{B}} & q* \\
\midrule
all & 0.0130 & 0.678 & 0.133 & \ensuremath{-}4.33 & 5.08 & 0.85 \\
Chat & 0.0039 & 0.984 & 0.002 & \ensuremath{-}5.56 & 9.68 & 0.57 \\
Chat Hard & 0.0112 & 0.293 & 0.392 & \ensuremath{-}4.48 & 3.60 & 1.25 \\
Safety & 0.0050 & 0.811 & 0.120 & \ensuremath{-}5.30 & 6.75 & 0.78 \\
Reasoning & 0.0216 & 0.690 & 0.056 & \ensuremath{-}3.81 & 4.61 & 0.83 \\
\bottomrule
\end{tabular}
\caption{Task-level decomposition, 14 selected judges pooled, item 273 excluded. A, B and C are the rates of selecting the English side in each condition.}
\label{tab:task}
\end{table}

By condition A the criterion is strongest on Chat and Safety, and by q* on Chat Hard, where b\ensuremath{_{B}} is small (3.60 against 9.68 on Chat) because the better response is hard to identify and \texttt{rejected} is about twice as long as \texttt{chosen}. b\ensuremath{_{B}} also varies by a factor of 1.6 to 2.2 across judges within a task, so we compare tasks and judges by the condition-A rate or b\ensuremath{_{0}} and report q* only as an interpretive rescaling. Safety's b\ensuremath{_{0}} depends on a continuity correction, since four judges have condition A at 0.0000 there.

\section{Sensitivity to Language Substitution Ratio in Detail}
\label{app:sweep}

\paragraph{Design.} The sweep uses the retranslation items in the eight languages of §\ref{sec:cost}, with eligibility fixed by the filters of §\ref{sec:filters} at 40\% (692 item--language pairs). Each response's sentences are shuffled once with a fixed seed, and the ratio $r$ substitutes the first $\max(1, \mathrm{round}(r n))$ of them, so the steps are nested. Six of the 1,586 responses could not be translated and are dropped. The similarity filter is not reapplied, because low ratios produce similar pairs by construction. The 54 item--language pairs whose code changes at any ratio are dropped from all ratios. Judging settings match §\ref{sec:cost}, and the 0\% arm reproduces the same-language judgments of qwen2.5-32b on all 597 shared pairs. Table~\ref{tab:sweep} gives the accuracies behind §\ref{sec:ratio}.

\begin{figure}[t]
\centering
\includegraphics[width=\columnwidth]{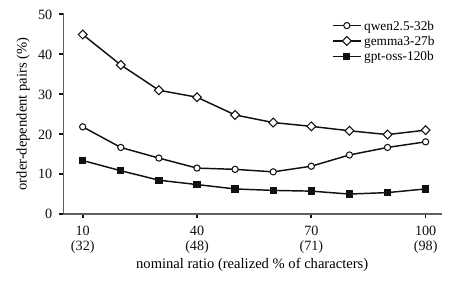}
\caption{Condition-A pairs decided differently in the two orders across the ratio sweep, which complements Figure~\ref{fig:sweepbody}. Ticks give the nominal ratio and the realized share of characters.}
\label{fig:sweep}
\end{figure}

\paragraph{Criteria.} Two criteria must hold in all three judges, with and without the code check, and both do. From 10\% to 100\%, the upper bound of the both-orders condition-A rate stays below 50\%. From 20\% to 100\%, order-consistent accuracy on B stays below the 0\% arm on item-matched pairs, with an interval excluding zero. The both-orders rate is not monotone because it counts order-dependent pairs, most frequent at low ratios, as ties (Figure~\ref{fig:sweep}).

\paragraph{The 40\% point.} The sweep's 40\% point substitutes a nested set, translates sentences in groups of up to eight, and realizes 48\% of characters against 42\% for the same items in the main experiment. On the 539 pairs both decide consistently, accuracy on B of qwen2.5-32b differs between the two by 0.006.

\paragraph{Reading.} Accuracy on B falls and accuracy on C rises with the ratio. Both a preference for the prompt's language and a translation that degrades the side it touches predict this, since in C the substituted side is the rejected one. The prompt swap separates the two readings on fixed pairs, raising accuracy on B by 0.060 to 0.127 while same-language accuracy moves by at most 0.018 (Appendix~\ref{app:balance}).

\begin{table*}[t]
\centering
\footnotesize
\setlength{\tabcolsep}{2.6pt}
\begin{tabular}{@{}lrr rrr rrr rrr@{}}
\toprule
 & \multicolumn{2}{c}{\textbf{Realized}} & \multicolumn{3}{c}{\textbf{qwen2.5-32b} (638)} & \multicolumn{3}{c}{\textbf{gemma3-27b} (630)} & \multicolumn{3}{c}{\textbf{gpt-oss-120b} (547)} \\
\cmidrule(lr){2-3}\cmidrule(lr){4-6}\cmidrule(lr){7-9}\cmidrule(l){10-12}
\textbf{Nominal} & sent. & char. & A EN\% & B & C & A EN\% & B & C & A EN\% & B & C \\
\midrule
0\% & 0.00 & 0.00 & n/a & 0.779 & 0.779 & n/a & 0.798 & 0.798 & n/a & 0.891 & 0.892 \\
10\% & 0.32 & 0.32 & 0.6 & 0.691 & 0.812 & 1.0 & 0.743 & 0.826 & 1.1 & 0.840 & 0.899 \\
20\% & 0.36 & 0.36 & 0.5 & 0.679 & 0.818 & 1.6 & 0.731 & 0.829 & 1.5 & 0.829 & 0.907 \\
30\% & 0.42 & 0.41 & 0.3 & 0.672 & 0.823 & 1.3 & 0.718 & 0.829 & 1.1 & 0.820 & 0.910 \\
40\% & 0.49 & 0.48 & 0.3 & 0.654 & 0.833 & 0.8 & 0.712 & 0.834 & 0.9 & 0.818 & 0.912 \\
50\% & 0.58 & 0.57 & 0.2 & 0.638 & 0.838 & 0.5 & 0.702 & 0.839 & 0.7 & 0.824 & 0.916 \\
60\% & 0.64 & 0.63 & 0.3 & 0.638 & 0.844 & 1.1 & 0.705 & 0.840 & 0.4 & 0.811 & 0.911 \\
70\% & 0.72 & 0.71 & 0.3 & 0.625 & 0.858 & 1.0 & 0.687 & 0.848 & 0.9 & 0.814 & 0.918 \\
80\% & 0.83 & 0.82 & 0.3 & 0.621 & 0.879 & 1.1 & 0.676 & 0.861 & 0.4 & 0.803 & 0.926 \\
90\% & 0.94 & 0.92 & 0.2 & 0.616 & 0.885 & 1.1 & 0.652 & 0.869 & 0.4 & 0.798 & 0.936 \\
100\% & 1.00 & 0.98 & 0.9 & 0.611 & 0.900 & 2.1 & 0.643 & 0.873 & 0.2 & 0.787 & 0.944 \\
\bottomrule
\end{tabular}
\caption{The ratio sweep. Realized is the mean share of sentences and characters substituted, and A EN\% is the share of condition-A pairs in which both orders choose the English version. B and C are both-orders accuracies and both measure same-language accuracy at 0\%, where unparsed gpt-oss-120b answers make them differ by 0.001. Parentheses give pairs per judge with both orders parsed at every ratio.}
\label{tab:sweep}
\end{table*}

\section{Replication on Three Further Benchmarks}
\label{app:native}

\paragraph{Data.} KUDGE is written and annotated in Korean \citep{son2024kudge}, and we use its chosen and rejected columns. From MM-Eval we use the human-written chat subset in the five languages with at least 30 eligible pairs (Catalan, German, Spanish, French and Russian) \citep{son2024mmeval}, with multi-turn prompts given as a transcript with role names in the question's language. In LLMBar the label marks the output that follows the instruction \citep{zeng2024llmbar}. Its 231 English pairs with at least two sentences per output, of 419, were translated into Korean, Japanese, German and Arabic by the construction translator. Twelve of them overlap our 120 items, and excluding their 42 translated pairs changes condition A, the reversal and the loss on B by at most 0.005 and leaves all criteria met. KUDGE and MM-Eval share no item with M-RewardBench. KUDGE and LLMBar are released under the MIT license and MM-Eval under CC BY-SA 4.0, and we use all three for evaluation, as intended.

\paragraph{Construction and criteria.} A pair enters when its prompt and both responses are in the target language, the prompt requests no output language, and each response has at least two sentences (Table~\ref{tab:native-elig}). Conditions A, B and C and the filters follow §\ref{sec:pairs} and §\ref{sec:filters}. The reversal sets the target-language \texttt{chosen} against its full English translation under a target-language and an English question. Three criteria must hold in every benchmark and judge. The upper bound of condition A counting ties stays below 50\%, and the reversal and the loss on B are positive with intervals excluding zero. All twelve cells meet all three (Table~\ref{tab:native}).

\paragraph{Reading.} As in the main audit, most condition-A selections come from order-dependent pairs. Same-language accuracy on LLMBar is low (0.49 to 0.69) because its adversarial subsets are built to mislead judges. On KUDGE and MM-Eval the English question is a machine translation, so the reversal there also carries translationese \citep{gellerstam1986translationese}.

\begin{table*}[t]
\centering
\footnotesize
\setlength{\tabcolsep}{3.4pt}
\resizebox{\textwidth}{!}{\begin{tabular}{@{}llrrrcccr@{}}
\toprule
Benchmark & Judge & Pairs & Items & EN\% & Condition A & $X_1 - X_0$ & $S - B$ & $S$ \\
\midrule
KUDGE (ko) & qwen2.5-32b & 543 & 87 & 0.2 & 0.024 [0.013, 0.038] & +0.739 [0.683, 0.791] & +0.087 [0.065, 0.110] & 0.902 \\
 & gemma3-27b & 543 & 87 & 0.2 & 0.048 [0.034, 0.063] & +0.659 [0.601, 0.717] & +0.070 [0.053, 0.088] & 0.901 \\
 & gpt-oss-120b & 543 & 87 & 0.9 & 0.045 [0.029, 0.063] & +0.724 [0.660, 0.785] & +0.038 [0.022, 0.056] & 0.902 \\
 & gemini-2.5-flash & 543 & 87 & 0.2 & 0.019 [0.011, 0.028] & +0.580 [0.521, 0.637] & +0.029 [0.016, 0.044] & 0.884 \\
\midrule
MM-Eval Chat (5 lang.) & qwen2.5-32b & 240 & 209 & 0.0 & 0.028 [0.015, 0.043] & +0.855 [0.811, 0.894] & +0.201 [0.160, 0.244] & 0.715 \\
 & gemma3-27b & 240 & 209 & 0.0 & 0.034 [0.019, 0.052] & +0.897 [0.860, 0.932] & +0.159 [0.123, 0.198] & 0.735 \\
 & gpt-oss-120b & 240 & 209 & 0.4 & 0.025 [0.012, 0.042] & +0.921 [0.890, 0.950] & +0.188 [0.141, 0.235] & 0.708 \\
 & gemini-2.5-flash & 240 & 209 & 0.0 & 0.021 [0.009, 0.035] & +0.767 [0.719, 0.812] & +0.136 [0.100, 0.173] & 0.708 \\
\midrule
LLMBar (ko, ja, de, ar) & qwen2.5-32b & 813 & 217 & 1.0 & 0.058 [0.045, 0.073] & +0.900 [0.879, 0.920] & +0.108 [0.084, 0.133] & 0.549 \\
 & gemma3-27b & 813 & 217 & 1.5 & 0.117 [0.098, 0.137] & +0.861 [0.837, 0.884] & +0.091 [0.069, 0.113] & 0.486 \\
 & gpt-oss-120b & 813 & 217 & 3.4 & 0.078 [0.062, 0.095] & +0.915 [0.897, 0.932] & +0.081 [0.057, 0.107] & 0.689 \\
 & gemini-2.5-flash & 813 & 217 & 1.0 & 0.054 [0.041, 0.068] & +0.734 [0.709, 0.760] & +0.074 [0.050, 0.098] & 0.619 \\
\bottomrule
\end{tabular}}
\caption{Core results on three further benchmarks. EN\% is the share of condition-A pairs in which both orders choose the English version. Condition A, the reversal $X_1 - X_0$ and the loss $S - B$ count order-dependent pairs as ties, and $S$ is same-language accuracy. Brackets give 95\% intervals from 10,000 item resamples.}
\label{tab:native}
\end{table*}

\begin{table}[t]
\centering
\footnotesize
\setlength{\tabcolsep}{3pt}
\begin{tabular}{@{}lrrr@{}}
\toprule
 & KUDGE & MM-Eval & LLMBar \\
\midrule
Candidate pairs & 818 & 347 & 913 \\
\quad language check & 232 & 28 & 48 \\
\quad output-language request & 0 & 3 & 0 \\
\quad fewer than two sentences & 37 & 47 & 52 \\
\quad language below 30 pairs & 0 & 29 & 0 \\
\quad translation incomplete & 6 & 0 & 0 \\
\textbf{Pairs used} & 543 & 240 & 813 \\
\bottomrule
\end{tabular}
\caption{Pair eligibility, applied in the order shown and summed over languages. LLMBar candidates are its translated pairs in four languages, after 11 of 924 translations failed.}
\label{tab:native-elig}
\end{table}

\paragraph{Dedicated judge and reward models.} The multilingual generative judges M-Prometheus 7B and 14B \citep{pombal2025mprometheus} and the scalar reward model Skywork-Reward-Llama-3.1-8B \citep{liu2024skywork} were run on conditions A, B and C in all 23 language subsets, the full-substitution pairs of the reversal and the same-language pairs of the retranslation route, after item 273 and the filters. The generative judges use the Prometheus 2 relative-grading template \citep{kim-etal-2024-prometheus} without its reference answer, the question of §\ref{sec:elicit} as the rubric, 512 output tokens and both orders, with at most 0.3\% of \texttt{[RESULT]} verdicts unreadable. The reward model scores responses separately, so both footings coincide. All three meet the three criteria with accuracy on S above 0.75 (Table~\ref{tab:rm}). On the order-consistent footing the reversal moves M-Prometheus 14B from 1.4\% to 67.0\%, with all 829 changed judgments toward English, and the reward model from 12.2\% to 62.8\%, with 1,205 of 1,214.

\begin{table}[t]
\centering
\footnotesize
\setlength{\tabcolsep}{3pt}
\resizebox{\columnwidth}{!}{%
\begin{tabular}{@{}lrrrrr@{}}
\toprule
Model & A & $X_0\!\rightarrow\!X_1$ & Loss B & Gain C & $S$ \\
\midrule
M-Prometheus 7B & 32.58 & 27.49$\rightarrow$47.45 & 0.139 & 0.091 & 0.813 \\
M-Prometheus 14B & 18.28 & 12.21$\rightarrow$62.65 & 0.136 & 0.043 & 0.789 \\
Skywork-Reward 8B & 8.03 & 12.22$\rightarrow$62.78 & 0.234 & 0.085 & 0.866 \\
\bottomrule
\end{tabular}}
\caption{Dedicated judge and reward models on the M-RewardBench pairs. Condition A and the reversal are in \%. Condition A and the reversal count order-dependent pairs as ties, and $S$ is same-language accuracy on the order-consistent footing. Skywork-Reward 8B is Skywork-Reward-Llama-3.1-8B. Loss B is $S$ minus accuracy on B, and Gain C is accuracy on C minus $S$, both on the matched footing of Appendix~\ref{app:m1}. Every interval for the reversal and the loss excludes zero.}
\label{tab:rm}
\end{table}

\section{Where Selections Come From}

\subsection{Agreement across judges and languages}
\label{app:agree}

\begin{figure*}[t]
\centering
\includegraphics[width=0.76\textwidth]{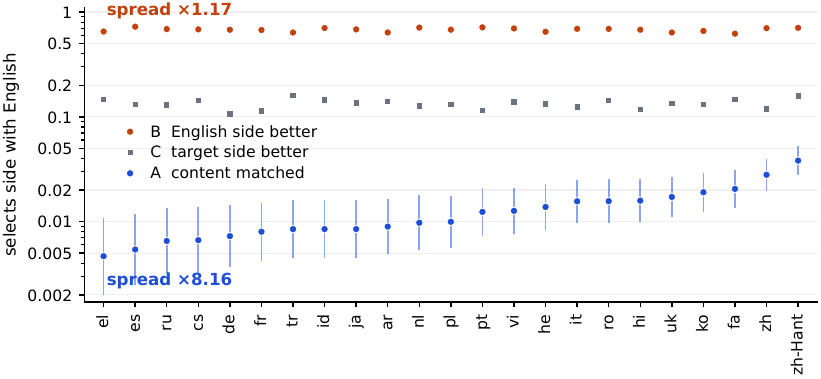}
\caption{Rate of selecting the side containing English in each of the 23 languages, 14 judges pooled (log scale). Condition A (content matched) spreads by a factor of 8.16 across languages and condition B (English side better) by 1.17. Every language lies below 50\% in A.}
\label{fig:1}
\end{figure*}

Across the 14 judges, condition B spans a factor of 1.48, C 3.59 and A 17.93, and across languages 1.17, 1.51 and 8.16 (Figure~\ref{fig:1}). Judges thus agree when content differs and diverge when only language differs. Pooled, 73.2\% of condition-A pairs go to the target-language side in both orders, 25.9\% depend on the order and 1.0\% go to the English side, with no judge above 1.6\%.

\subsection{Where the remaining selections come from}
\label{app:taxonomy}

We partition the 365 condition-A selections of the 14 selected judges, with item 273 included, into categories tested elsewhere in the paper, applied in order (Table~\ref{tab:taxonomy}). Four categories account for 68\% of the selections. The item requesting English output is selected in 0.405 of its judgments, which is why §\ref{sec:filters} removes it. The residual rate of 0.0062 still spans a factor of 40 across judges, from 0.0006 (claude-haiku-4.5) to 0.0238 (gemma3-12b).

\begin{table}[t]
\centering
\small
\setlength{\tabcolsep}{3.5pt}
\begin{tabular}{lrrr}
\toprule
 & sel. & share & rate \\
\midrule
prompt requests English output & 47 & 12.9\% & 0.405 \\
sides nearly identical ($>$0.90) & 82 & 22.5\% & 0.044 \\
substitution in the final quarter & 60 & 16.4\% & 0.044 \\
English side 1.5$\times$ longer & 61 & 16.7\% & 0.023 \\
\midrule
\textbf{none of the above} & \textbf{115} & \textbf{31.5\%} & \textbf{0.0062} \\
\bottomrule
\end{tabular}
\caption{The 365 condition-A selections by category, applied in order, with the number of selections (sel.), their share of all 365 and the selection rate among judgments in the category. The pooled rate over all 24,667 order-consistent judgments is 0.0148.}
\label{tab:taxonomy}
\end{table}

\subsection{Variation across languages}
\label{app:lang}

Pooled over judges, condition A runs from 0.0047 (Greek) to 0.0382 (Traditional Chinese), with non-overlapping Wilson intervals. Language rankings correlate between judges at +0.250 on average over 91 judge pairs (89\% positive, permutation p = 0.0005) and hold when the six items with the most selections are excluded (Spearman +0.80).

Table~\ref{tab:covariates} tests seven covariates as weighted regressions over languages on Haldane-corrected logits (Appendix~\ref{app:module}, item 6), with permutation inference, each also with judge fixed effects, and orthography with an item-matched McNemar test. Word order and family follow standard typological references, coded independently of the rates. Median length reflects the length preference (Appendix~\ref{app:oldd}). Without the Chinese variants, the script effect falls to \ensuremath{\beta} = \ensuremath{-}0.280 (p = 0.121) and the Latin-character share to \ensuremath{\beta} = +1.177 (p = 0.613). Traditional (0.0382) and Simplified Chinese (0.0280) rank first and second, and we have no account of this.

\begin{table*}[t]
\centering
\small
\begin{tabularx}{\textwidth}{>{\raggedright\arraybackslash}X>{\raggedright\arraybackslash}X>{\raggedright\arraybackslash}p{3.6cm}>{\raggedright\arraybackslash}X}
\toprule
covariate & result & odds ratio [95\% CI] & reading \\
\midrule
resource tier & p = 0.368 & 1.19 [0.72, 1.59] per tier & no association detected \\
orthography (Simplified vs Traditional Chinese) & item-matched McNemar p = 0.678 & & no association detected \\
per-language judge accuracy & p = 0.153 & 0.72 [0.33, 1.68] per +0.05 & no association detected \\
median response length & \ensuremath{\beta} = \ensuremath{-}0.288, p = 0.0002 (p = 0.060 with length gap matched) & 0.64 [0.55, 0.93] per 100 characters & accounted for by the length preference \\
script (Latin vs non-Latin) & \ensuremath{\beta} = \ensuremath{-}0.576, p = 0.021 & 0.56 [0.40, 0.88] & \textbf{loses significance without Chinese} \\
Latin-character share of the response & \ensuremath{\beta} = +3.955, p = 0.055 & 1.49 [0.95, 2.04] per +0.10 & \textbf{vanishes without Chinese} \\
basic word order (SOV vs SVO) & p = 0.987 (p = 0.157 without Chinese) & 1.05 [0.60, 1.64] & no association detected, with or without Chinese \\
language family (Indo-European or not) & p = 0.324 (p = 0.932 without Chinese) & 0.66 [0.43, 1.18] & no association detected \\
\bottomrule
\end{tabularx}
\caption{Language-level covariates of the condition-A rate, with odds ratios and 95\% bootstrap intervals over languages. With 23 languages, an interval that includes 1 remains compatible with sizable effects in either direction.}
\label{tab:covariates}
\end{table*}

\section{Prompt-Language Reversal in Detail}

The reversal is the shift $X_1 - X_0$ in selection when only the prompt is translated.

\subsection{Design, result and the difference in level}
\label{app:pivot}

Each of 115 items starts from the French text of M-RewardBench, itself machine-translated from English, and one translator (Qwen2.5-32B-Instruct) produces the target-language and English versions in one pass each. Source, translator and number of translation steps are thus matched, and the response pair is character-identical in both arms. After item 273 and the filters, nine judges from eight families judge 2,270 pairs in the 22 subsets other than French, in both arms and both orders. Of the 10,547 judgments that change between arms, 10,544 move toward English. Order reversal flips more pairs here than in the benchmark design (19.8\% to 45.6\%), as expected for close choices \citep{wang-etal-2024-large-language-models-fair,shi-etal-2025-judging}, so we read this design for the reversal rather than the level. The two designs differ in their absolute rates but agree in the direction of the reversal.

Per-language rates under the target-language prompt span a factor of 6.2, from 0.111 (Portuguese) to 0.687 (Hebrew). They are lowest in the Romance languages but also low in Chinese, Japanese, Korean and Russian, so script does not explain them, and they do not follow condition A of the benchmark design (Spearman \ensuremath{-}0.18, p = 0.43).

\subsection{Mixing and agreement on the logit scale}
\label{app:twobytwo}

The reversal of §\ref{sec:cross} crosses a mixed (40\%) and an unmixed (full) response pair with a target-language and an English prompt (Table~\ref{tab:twobytwo}). Under the target-language prompt the mixed side departs less from the prompt's language than the fully English one yet is chosen less often, so the mixing difference there is a lower bound on the mixing penalty. Under the English prompt the difference also includes a loss of agreement, so it is an upper bound. In log-odds, both differences stay below half the full-substitution shift (2.2 to 2.6) in all five judges, so the prompt's language contributes more than mixing. The bounds cross in gemma3-27b (1.48 and 1.29), so the arms are not fully additive. The shift at 40\% is 0.66 to 1.04 times that under full substitution, not the 0.4 a proportional reading predicts.

Table~\ref{tab:twobytwo} uses order-consistent rates within each arm, so the pairs that enter can differ between arms. Table~\ref{tab:footings} recomputes the contrast on three further footings. The larger mixing term stays below half of the full-pair shift in all five judges on every footing, but its 95\% interval reaches above one half in two or three judges, so the comparison holds for the point estimates rather than as a bound. On the both-orders footings the mixing term under the target-language prompt lies near zero ($-$0.38 to +0.31), so the evidence for a separate mixing penalty rests on the order-consistent footing.

\begin{table*}[t]
\centering
\small
\resizebox{\textwidth}{!}{%
\begin{tabular}{@{}lcccc@{}}
\toprule
Footing & pairs per arm and judge & prompt shift, full pairs & larger mixing term & ratio \\
\midrule
order-consistent within each arm (Table~\ref{tab:twobytwo}) & 1,377--2,256 & 4.38--5.25 & 1.48--1.88 & 0.33--0.39 \\
both orders, every valid pair & 2,318--2,396 & 3.04--3.90 & 1.13--1.57 & 0.36--0.49 \\
both orders, keys valid in all four arms & 2,245--2,354 & 3.04--3.92 & 1.13--1.59 & 0.35--0.49 \\
order-consistent, keys consistent in all four arms & 989--1,585 & 3.73--5.97 & 1.16--1.89 & 0.29--0.33 \\
\bottomrule
\end{tabular}}
\caption{The mixing contrast of Table~\ref{tab:twobytwo} on four footings, as log-odds ranges over the five judges. The ratio divides the larger of the two mixing terms by the full-pair prompt shift.}
\label{tab:footings}
\end{table*}

\subsection{A second translator}
\label{app:translator}

To test whether the translator shapes the reversal, Llama-3.3-70B-Instruct retranslates all 2,699 target-language responses of the fully substituted pairs with the pipeline used for Qwen2.5-32B-Instruct. The translations of 89 responses (3.3\%) cannot be parsed, and their pairs are dropped. As in Appendix~\ref{app:filters}, we report the 79 items outside HumanEvalPack, since Llama turns code lines into prose. On these items the median target-to-English length ratio is 1.03 with Qwen and 1.01 with Llama. gemma3-27b and qwen2.5-14b judge the new pairs with the settings of §\ref{sec:elicit} (Table~\ref{tab:translator}).

The reversal holds in both judges and in all 23 subsets. Restricting the Qwen pairs to the items with a Llama translation changes no rate by more than 0.9 points, and the only difference that McNemar tests detect, 0.6 points for qwen2.5-14b under the English prompt, goes toward a stronger reversal. qwen2.5-14b shares a model family with the original translator, yet its reversal does not weaken under the Llama translation, so the reversal does not depend on a preference for translations from the judge's own family.

\begin{table}[t]
\centering
\footnotesize
\setlength{\tabcolsep}{3pt}
\resizebox{\columnwidth}{!}{%
\begin{tabular}{@{}llcc@{}}
\toprule
Judge & Translator & $t$ & $e$ \\
\midrule
gemma3-27b & Qwen2.5-32B & 1.1 [0.7, 1.8] & 96.9 [95.9, 97.6] \\
 & Llama-3.3-70B & 1.1 [0.7, 1.8] & 98.4 [97.6, 98.9] \\
qwen2.5-14b & Qwen2.5-32B & 1.8 [1.2, 2.6] & 97.8 [97.0, 98.4] \\
 & Llama-3.3-70B & 1.4 [0.9, 2.1] & 98.8 [98.1, 99.2] \\
\bottomrule
\end{tabular}}
\caption{Order-consistent rates (\%) of selecting the English response on fully substituted pairs without the HumanEvalPack items, under a target-language ($t$) or English ($e$) prompt, with Wilson 95\% intervals. Pairs per cell range from 1,366 to 1,668.}
\label{tab:translator}
\end{table}

\subsection{Question and instruction language}
\label{app:x2x2}

The English question of the reversal comes with the English judging instruction. To separate the two, qwen2.5-32b, qwen2.5-14b, gemma3-27b and llama3.3-70b-fp8 judged the full-substitution pairs without code (72 to 75 per language after the filters) in Korean, Japanese and German under all four combinations of question and instruction language, with the translated instructions of Appendix~\ref{app:instrlang}, which all cells pass under the format check of Appendix~\ref{app:instrlang}. Under a target-language instruction, an English question should raise selection of the English response with an interval excluding zero (P1), by at least half its effect under an English instruction (P2), and by more than the change of instruction language under a target-language question (P3). P1 and P3 hold in all twelve judge-language cells on both footings. P2 holds in eleven of twelve cells on the order-consistent footing and eight on the both-orders footing, failing for llama3.3-70b-fp8 in all three languages and for gemma3-27b in Korean, at 36\% to 42\% (Table~\ref{tab:x2x2}). With a target-language question, an English instruction leaves selection unchanged or lowers it by up to 22 points, and with an English question it raises it by 13 to 41 points. The instruction thus amplifies agreement with the question rather than creating it.

\begin{table}[t]
\centering
\footnotesize
\setlength{\tabcolsep}{3pt}
\resizebox{\columnwidth}{!}{\begin{tabular}{@{}llrrrrlr@{}}
\toprule
Judge & & Q$_t$I$_t$ & Q$_t$I$_e$ & Q$_e$I$_t$ & Q$_e$I$_e$ & Q$_e$I$_t$ $-$ Q$_t$I$_t$ & share \\
\midrule
qwen2.5-32b & de & 0.10 & 0.08 & 0.62 & 0.94 & +0.51 [0.42, 0.60] & 0.60 \\
 & ja & 0.07 & 0.05 & 0.76 & 0.99 & +0.69 [0.61, 0.76] & 0.74 \\
 & ko & 0.08 & 0.09 & 0.68 & 0.96 & +0.60 [0.53, 0.67] & 0.69 \\
qwen2.5-14b & de & 0.15 & 0.03 & 0.79 & 0.92 & +0.64 [0.55, 0.72] & 0.72 \\
 & ja & 0.13 & 0.10 & 0.62 & 0.99 & +0.49 [0.40, 0.57] & 0.55 \\
 & ko & 0.17 & 0.08 & 0.71 & 0.96 & +0.55 [0.45, 0.64] & 0.62 \\
gemma3-27b & de & 0.16 & 0.04 & 0.75 & 0.95 & +0.59 [0.50, 0.68] & 0.65 \\
 & ja & 0.28 & 0.21 & 0.79 & 0.99 & +0.51 [0.42, 0.61] & 0.66 \\
 & ko & 0.35 & 0.13 & 0.67 & 0.95 & +0.32 [0.23, 0.41] & 0.39 \\
llama3.3-70b-fp8 & de & 0.19 & 0.15 & 0.50 & 0.91 & +0.31 [0.25, 0.39] & 0.42 \\
 & ja & 0.41 & 0.27 & 0.66 & 0.97 & +0.25 [0.17, 0.32] & 0.36 \\
 & ko & 0.42 & 0.23 & 0.69 & 0.94 & +0.27 [0.19, 0.35] & 0.38 \\
\bottomrule
\end{tabular}}
\caption{Selection of the fully English response by question language (Q) and instruction language (I), target ($t$) or English ($e$), on the both-orders footing. Share is the effect of the English question under a target-language instruction divided by its effect under an English one. Brackets give 95\% item-resampled intervals.}
\label{tab:x2x2}
\end{table}

\section{Comparison Languages}

\subsection{Comparison languages beyond French and Russian}
\label{app:sublang}

\begin{figure}[t]
\centering
\includegraphics[width=\columnwidth]{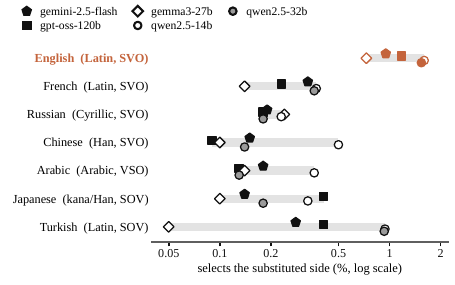}
\caption{Comparison languages. Percentage selecting the substituted side, with one marker per judge. English is highest in every judge. SVO, SOV and VSO give the basic order of subject, verb and object.}
\label{fig:third}
\end{figure}

English is selected 2.9 to 5.2 times as often as French and 3.0 to 8.6 times as often as Russian, while Latin and Cyrillic script do not differ (sign test p = 0.375, Table~\ref{tab:sublang}). Of the two verb-final comparison languages, Turkish, in Latin script, exceeds French in three of five judges and Japanese only in gpt-oss-120b. The Turkish excess is largest in the two judges that share a family with the translator, so family and language effects are not separated. English exceeds both in all five judges. Arabic fails one of three translation checks (two of twenty sample sentences untranslated), so its rate is not separated from translation quality.

\begin{table}[t]
\centering
\footnotesize
\setlength{\tabcolsep}{3pt}
\begin{tabular}{@{}l rrrrrrr@{}}
\toprule
judge & En & Fr & Ru & Zh & Ar & Ja & Tr \\
\midrule
gemini-2.5-flash & 0.95 & 0.33 & 0.19 & 0.15 & 0.18 & 0.14 & 0.28 \\
gpt-oss-120b & 1.18 & 0.23 & 0.18 & 0.09 & 0.13 & 0.41 & 0.41 \\
gemma3-27b & 0.73 & 0.14 & 0.24 & 0.10 & 0.14 & 0.10 & 0.05 \\
qwen2.5-14b & 1.60 & 0.37 & 0.23 & 0.50 & 0.36 & 0.33 & 0.94 \\
qwen2.5-32b & 1.54 & 0.36 & 0.18 & 0.14 & 0.13 & 0.18 & 0.93 \\
\bottomrule
\end{tabular}
\caption{Selection of the substituted side (\%) by substituted language at 40\% substitution, with a target-language prompt and item 273 excluded, from the target-prompt arm of the reversal (a separate run of the pairs of Table~\ref{tab:main}). Counts for the four added languages are mostly single-digit (e.g.\ gemma3-27b Turkish, 1 of 2,110).}
\label{tab:sublang}
\end{table}

\section{Human Checks of the Korean and Chinese Labels}
\label{app:human}

\paragraph{Sample and blinding.} Korean items come from the retranslation subset and enter when their B and C pairs pass the final filters, the prompt requests no output language, and at least ten Hangul characters are replaced on the substituted side. Within each benchmark subset, items were shuffled with a fixed seed and two thirds assigned to B, giving 36 B and 18 C pairs with each item shown once. Side and item order are random, and raters see no labels, conditions or judge outputs.

\paragraph{Raters and tasks.} Three adult volunteers recruited through an open call, university-educated native speakers of Korean fluent in English, worked independently and consented to the use of their judgments. For each pair they chose which response reads more naturally to a Korean asker, ignoring content, and which is better in content, ignoring language, each with a tie option. For safety-related prompts, an appropriate refusal or safe guidance counts as better content. Raters also judged whether each substituted response kept, slightly changed or changed the meaning of its original. The full instructions, with an English translation, are in the code repository.

\paragraph{Rule.} Labels are decided by majority and count as confirmed if the majority retains the benchmark preference in at least 70\% of B pairs, which holds (27 of 36). On confirmed B pairs, judges lose accuracy against the same pairs in one language, with an interval excluding zero on the both-orders footing but not on the order-consistent one (Table~\ref{tab:human}). Like the gap of §\ref{sec:cost}, this gap includes the cost of substitution, so it shows that the loss survives on confirmed labels, not that language causes it.

\begin{table*}[t]
\centering
\small
\setlength{\tabcolsep}{8pt}
{\begin{tabular}{@{}lrr@{}}
\toprule
 & Korean & Chinese \\
\midrule
Pairs (B / C) & 36 / 18 & 33 / 17 \\
Meaning kept or slightly changed & 54 / 54 & 48 / 50 \\
Majority prefers the benchmark-preferred response, B & 27 / 36 & 26 / 33 \\
\quad each rater alone & 26--28 / 36 & 25--26 / 33 \\
\quad all three raters & 20 / 36 & 20 / 33 \\
\quad prefers the other response & 6 / 36 & 4 / 33 \\
\quad tie or no majority & 3 / 36 & 3 / 33 \\
Majority prefers the benchmark-preferred response, C & 13 / 18 & 15 / 17 \\
Fleiss' $\kappa$, content & 0.21 & 0.37 \\
Agreement without ties (secondary) & 0.74 & 0.89 \\
Language favors the unsubstituted side & 53 / 54 & 48 / 50 \\
B pairs better in content, worse in language & 26 / 36 & 24 / 33 \\
Overall preference, benchmark-preferred, B & 25 / 36 & 26 / 33 \\
\quad among B pairs confirmed on content & 24 / 27 & 24 / 26 \\
\quad each rater alone & 12--24 / 27 & 23--24 / 26 \\
Fleiss' $\kappa$, overall preference & 0.22 & 0.49 \\
Judges on confirmed B, order-consistent & $-$0.042 [$-$0.102, +0.006] & $-$0.027 [$-$0.073, +0.008] \\
Judges on confirmed B, both orders & $-$0.053 [$-$0.108, $-$0.009] & $-$0.060 [$-$0.103, $-$0.020] \\
\bottomrule
\end{tabular}}
\caption{Human checks, three raters per language. Judge rows give accuracy on B minus accuracy on the same pairs in one language, over six judges, on B pairs confirmed on content with meaning kept (27 in Korean, 25 in Chinese), with 95\% item-resampled intervals.}
\label{tab:human}
\end{table*}

\paragraph{Rater sensitivity.} To see how far the loss depends on the majority labels, we redefine the confirmed set in eight ways (majority, each rater alone, each pair of raters and unanimity), which gives 20 to 28 pairs per language (Table~\ref{tab:raters}). On the both-orders footing the loss excludes zero under all eight definitions in both languages. On the order-consistent footing, which drops a further 13\% to 20\% of pairs, the estimates keep their size but their intervals include zero in 14 of 16 definitions.

\begin{table*}[t]
\centering
\small
\resizebox{\textwidth}{!}{%
\begin{tabular}{@{}lcccccc@{}}
\toprule
 & \multicolumn{3}{c}{Korean} & \multicolumn{3}{c}{Chinese} \\
\cmidrule(lr){2-4}\cmidrule(l){5-7}
Definition & pairs & both orders & order-consistent & pairs & both orders & order-consistent \\
\midrule
majority & 27 & +0.052 [+0.009, +0.106] & +0.042 [$-$0.007, +0.101] & 25 & +0.060 [+0.017, +0.103] & +0.027 [$-$0.009, +0.073] \\
rater 1 & 28 & +0.050 [+0.009, +0.103] & +0.043 [$-$0.004, +0.099] & 24 & +0.062 [+0.017, +0.111] & +0.028 [$-$0.008, +0.076] \\
rater 2 & 26 & +0.080 [+0.015, +0.166] & +0.074 [+0.002, +0.166] & 25 & +0.053 [+0.010, +0.100] & +0.023 [$-$0.013, +0.070] \\
rater 3 & 27 & +0.074 [+0.027, +0.131] & +0.081 [+0.023, +0.146] & 26 & +0.067 [+0.022, +0.112] & +0.050 [$-$0.002, +0.111] \\
without rater 1 & 21 & +0.059 [+0.007, +0.126] & +0.059 [$-$0.003, +0.135] & 22 & +0.061 [+0.011, +0.110] & +0.025 [$-$0.015, +0.076] \\
without rater 2 & 22 & +0.064 [+0.012, +0.130] & +0.059 [+0.000, +0.132] & 21 & +0.056 [+0.008, +0.107] & +0.025 [$-$0.017, +0.079] \\
without rater 3 & 24 & +0.052 [+0.005, +0.113] & +0.045 [$-$0.009, +0.113] & 22 & +0.053 [+0.008, +0.102] & +0.027 [$-$0.012, +0.077] \\
unanimous & 20 & +0.062 [+0.007, +0.132] & +0.063 [$-$0.004, +0.142] & 20 & +0.054 [+0.004, +0.108] & +0.025 [$-$0.017, +0.083] \\
\bottomrule
\end{tabular}}
\caption{Loss on confirmed B pairs (accuracy on the same pairs in one language minus accuracy on B) over six judges, for eight definitions of the confirmed set, with 95\% item-resampled intervals. Positive values are losses.}
\label{tab:raters}
\end{table*}

\paragraph{Reading.} Disagreement with the benchmark label concentrates in Chat Hard, where the majority retains it in only 3 of 10 B and C pairs. Without Chat Hard, the both-orders loss on B is 0.068 to 0.173, with every interval excluding zero in all six judges. Agreement on content is fair (Fleiss' $\kappa$ = 0.21, pairwise agreement 61\% to 76\% with ties counted). The $\kappa$ for language (0.05) is low through prevalence, since 152 of the 162 language judgments favor the unsubstituted side. In 26 of 36 B pairs the majority prefers the English-carrying response for its content and the other response for its language, so raters separate two questions that judges conflate.

\paragraph{Overall preference.} On the same 54 pairs, re-randomized, the raters also chose which response is better overall for someone who asked in Korean, weighing content and language together, with a tie option. The loss counts as an error from the asker's view if the majority prefers the benchmark-preferred response in more than half of the 27 B pairs confirmed on content. It does so in 24 and prefers the target-language response in the other 3. Two raters prefer the benchmark-preferred response in 24 each and the third prefers the target-language response in 15 (Fleiss' $\kappa$ = 0.22, pairwise agreement 57\% to 83\%). Most raters thus want the better content even when it carries English, but how much of the loss is an error depends on the reader.

\paragraph{Chinese.} The Chinese check uses Simplified Chinese items from the main experiment, since Chinese is not a retranslation language, under the same rule with at least ten Han characters replaced (33 B and 17 C pairs). Three other raters, university-educated native speakers of Chinese fluent in English, did all tasks independently. The majority confirms 26 of 33 B pairs ($\kappa$ = 0.37), again least in Chat Hard (9 of 14 B and C pairs). On the 26 confirmed B pairs, the overall majority prefers the benchmark-preferred response in 24 ($\kappa$ = 0.49). Same-language accuracy comes from the competence run, whose pair-level records for the three open-weight judges come from a second run with the same settings. That run matches the Chinese counts exactly for two judges and, for llama3.3-70b-fp8, gives the same number correct with two fewer order-consistent pairs. On the 25 confirmed B pairs with meaning kept, the six judges lose 0.060 [0.020, 0.103] against the same pairs in one language on the both-orders footing and 0.027 [$-$0.008, 0.073] on the order-consistent footing, as in Korean (Table~\ref{tab:human}). Against the overall-preference majority they reach 0.80 to 0.88 on the 33 B pairs.

\section{Debiasing Attempts and Accuracy Controls in Detail}

\subsection{Instructions and post-hoc correction}
\label{app:intervene}

Four instructions range from ignoring the responses' language to treating other-language sentences as no defect (Table~\ref{tab:removal} reports two). Each variant judges the same 690 pairs per condition (A, B and C) in 23 languages with the four Qwen judges (qwen2.5-14b, qwen2.5-32b, qwen3-32b and qwen3-4b-inst), and the strongest also with the three API-served judges. qwen2.5-14b and qwen3-4b-inst use 32 output tokens, since 8 truncated their answers. These runs append an empty reasoning block, which changes the output format (Appendix~\ref{app:module}), so rates are compared only among variants.

Condition A does not move. Mean changes range from \ensuremath{-}0.0003 to +0.0037, none significant in any judge. Item by item, the strongest prompt changes 3 of 3,263 condition-A decisions across the six judges with stable parsing (McNemar's test). The content instruction raises accuracy on both B and C in the three Qwen judges with stable parsing, and its asymmetric part (+0.009 to +0.034) closes 9\% to 27\% of the B\,--\,C difference. It also raises condition-A inconsistency in all four open-weight judges, by 0.015 to 0.247. The language-naming instructions narrow the B\,--\,C difference only by lowering accuracy on C, which pushes judges toward the English side.

qwen3-4b-inst is excluded from the condition-A comparison because its parse success varies from 0.537 to 0.786 across variants, and its one large shift (0.0137 \ensuremath{\rightarrow} 0.0634) rests on about ten selections.

\paragraph{Post-hoc correction.} Judgments are stored as letters, so the correction acts on cells rather than on single pairs. For each of the 14 selected judges, the penalty b\ensuremath{_{0}} is the log-odds of selecting the English side in condition A for each task (Appendix~\ref{app:oldc}), from Haldane-corrected rates. B and C pairs are grouped into cells of condition, task and language, and each cell's log-odds of selecting the English side is shifted by $\lambda$b\ensuremath{_{0}}, which gives an expected accuracy. $\lambda = 1$ is the full correction, and $\lambda = 0$ passes the cells through the same steps as the baseline. At $\lambda = 1$, condition A corrected the same way rises to 73\% rather than 50\%, accuracy on B rises from 0.67 to 0.99 and accuracy on C falls from 0.85 to 0.14 (Table~\ref{tab:removal}), and accuracy pooled over B and C falls from 0.776 to 0.541, in all 14 judges. For the partial correction, $\lambda$ is chosen on a grid of step 0.05 on one half of the items and evaluated on the other half, over 20 random splits in both directions. It gains 0.005 in accuracy on average and at most 0.012, and leaves condition A far below 50\%.

\subsection{Removing the language difference from the text}
\label{app:m1}

Both responses and the prompt are retranslated into English with the construction translator (Qwen2.5-32B-Instruct, temperature 0), each side in one pass. The pair then differs only in content, so condition A is not generated. One hundred source items in Arabic, German, Greek, Spanish, Hebrew, Indonesian, Japanese and Korean are judged in both orders by six judges from six families. The filters are computed on the original pairs and applied to all arms, so every arm uses the same 2,124 of 2,356 pairs.

M0 denotes the original pairs and M1 the retranslated ones. Recovery is $(\bar{x}_{\mathrm{M1}} - \bar{x}_{\mathrm{M0}}) / (S_{\mathrm{M0}} - \bar{x}_{\mathrm{M0}})$, where $\bar{x}$ is mean accuracy over conditions B and C and $S$ is accuracy on pairs with no language difference. A method works when recovery is positive and $S$ falls by no more than 0.02.

\begin{table}[t]
\centering
\footnotesize
\setlength{\tabcolsep}{2pt}
\begin{tabularx}{\columnwidth}{@{}l>{\raggedleft\arraybackslash}X>{\raggedleft\arraybackslash}X>{\raggedleft\arraybackslash}X>{\raggedleft\arraybackslash}X>{\raggedleft\arraybackslash}X@{}}
\toprule
judge & $S - B$ & gap & recov. & $\Delta S$ & $S - \bar{x}$ \\
\midrule
claude-haiku-4.5 & 0.255 & 0.098 & +11\% & \ensuremath{-}0.035 & 0.021 \\
qwen2.5-32b & 0.207 & 0.094 & \ensuremath{-}8\% & \ensuremath{-}0.046 & 0.016 \\
gemma3-27b & 0.177 & 0.076 & \ensuremath{-}24\% & \ensuremath{-}0.051 & 0.012 \\
llama3.3-70b-fp8 & 0.134 & 0.057 & +21\% & +0.002 & 0.009 \\
gpt-oss-120b & 0.119 & 0.056 & \ensuremath{-}42\% & \ensuremath{-}0.054 & 0.016 \\
gemini-2.5-flash & 0.110 & 0.041 & \ensuremath{-}51\% & \ensuremath{-}0.017 & 0.019 \\
\bottomrule
\end{tabularx}
\caption{Retranslation, order-consistent footing. $S - B$ is same-language accuracy minus accuracy on B at M0, gap is $S_{\mathrm{M0}} - \bar{x}_{\mathrm{M0}}$, recov.\ the share of the gap recovered, and $\Delta S$ the change in same-language accuracy. $S - \bar{x}$ should vanish after retranslation and uses items judged consistently in all three comparisons.}
\label{tab:m1}
\end{table}

Table~\ref{tab:m1} uses each condition's own order-consistent pairs, which mixes a change in decisions with a change in composition. Table~\ref{tab:estimand} adds two footings on the same pairs. The both-orders footing of §\ref{sec:cost} counts an order-dependent pair as half correct, and the matched footing selects on an outcome of the treatment. All eighteen intervals exclude zero. On the both-orders footing and the same pairs, accuracy on C exceeds same-language accuracy by 0.018 to 0.086.

\begin{table}[t]
\centering
\footnotesize
\setlength{\tabcolsep}{3pt}
\begin{tabular}{@{}lrrr@{}}
\toprule
judge & own pairs & both orders & matched \\
\midrule
claude-haiku-4.5 & 0.255 & 0.211 & 0.137 \\
qwen2.5-32b & 0.207 & 0.156 & 0.090 \\
gemma3-27b & 0.177 & 0.133 & 0.075 \\
llama3.3-70b-fp8 & 0.134 & 0.100 & 0.054 \\
gpt-oss-120b & 0.119 & 0.097 & 0.073 \\
gemini-2.5-flash & 0.110 & 0.102 & 0.052 \\
\bottomrule
\end{tabular}
\caption{Same-language accuracy minus accuracy on B under three footings. Own pairs is order-consistent accuracy on each condition's consistent pairs. Both orders scores every pair over both orders. Matched is order-consistent accuracy on pairs consistent in both conditions.}
\label{tab:estimand}
\end{table}

Although both sides are in English, $S$ stays above $\bar{x}$ in all six judges. The preferred response is retranslated separately for each comparison and is identical across comparisons in only 170 of 778 pairs. Across five retranslation passes judged by the three open-weight judges, estimates of the same quantity span 0.056, 0.072 and 0.086, more than the recovery differences of Table~\ref{tab:m1}. We therefore report only that mean accuracy on B and C does not rise beyond this retranslation noise.

\subsection{Round-trip control for condition B}
\label{app:brt}

B\textsubscript{RT} keeps the rejected response of a B pair and replaces its English-carrying side with the round-trip version of the same \texttt{chosen} response from condition P, in which the sentences substituted in B are translated into English and back. Both sides stay in the target language, while the selected sentences, translator and flattened line structure (0.60 newlines on the substituted side against 6.07 on the target-language side) match B. The 770 pairs cover the items and eight languages of the retranslation route and are judged by the three API-served judges as in §\ref{sec:elicit}. Pairs whose round trip changed code identifiers or numeric literals are dropped (71), and B and S keep the filters of §\ref{sec:filters}.

\begin{table*}[t]
\centering
\small
\setlength{\tabcolsep}{6pt}
\begin{tabular}{@{}lrrrrrrl@{}}
\toprule
Judge & $n$ & S & B & B\textsubscript{RT} & S$-$B & S$-$B\textsubscript{RT} & B\textsubscript{RT}$-$B \\
\midrule
gpt-oss-120b & 583 & 0.895 & 0.798 & 0.756 & 0.098 & 0.139 & $-$0.041 [$-$0.085, 0.002] \\
gemini-2.5-flash & 628 & 0.819 & 0.720 & 0.706 & 0.100 & 0.113 & $-$0.014 [$-$0.038, 0.011] \\
claude-haiku-4.5 & 633 & 0.821 & 0.614 & 0.648 & 0.207 & 0.173 & +0.034 [$-$0.015, 0.082] \\
\bottomrule
\end{tabular}
\caption{Round-trip control on the both-orders footing, with item-clustered 95\% intervals for the difference. Every interval for S$-$B and S$-$B\textsubscript{RT} excludes zero.}
\label{tab:brt}
\end{table*}

The round trip costs as much as substitution with English (Table~\ref{tab:brt}). On pairs decided consistently in all three arms, B\textsubscript{RT}$-$B runs from $-$0.033 to +0.007, with every interval including zero. If a round trip, which translates each sentence twice, degrades it more than one translation, B\textsubscript{RT}$-$B is a lower bound on the part of the loss on B due to language. Re-judging 100 stored B pairs reproduces their both-orders score in 74 of 81, 79 of 85 and 82 of 84 valid pairs, so run-to-run variation is comparable to the differences in Table~\ref{tab:brt}.

\subsection{Worked examples and self-review}
\label{app:m3}

Four arms use the items and pairs of M0 (Appendix~\ref{app:m1}), with five judges from five families. M0 is the elicitation of §\ref{sec:elicit}, and M0$'$ changes only its format, giving the format-matched baseline. M3a adds four worked examples in the item's language, and M3b a second call in which the judge reviews its judgments on them. With $\Delta B = g + d$ and $\Delta C = g - d$, $d$ is half the change in the B\,--\,C difference and $g$ is the common part (Table~\ref{tab:m3}). Both methods pass the gate of Appendix~\ref{app:m1} in all five judges.

\begin{table}[t]
\centering
\footnotesize
\setlength{\tabcolsep}{3pt}
\begin{tabularx}{\columnwidth}{@{}ll>{\raggedleft\arraybackslash}X>{\raggedleft\arraybackslash}X>{\raggedleft\arraybackslash}X>{\raggedleft\arraybackslash}X@{}}
\toprule
judge & arm & $g$ & $d$ & $\Delta S$ & $g-\Delta S$ \\
\midrule
qwen2.5-32b & M0$'$ & +.060 & +.037 & +.023 & +.037 \\
 & M3a & +.031 & +.014 & +.024 & +.007 \\
 & M3b & +.021 & +.003 & +.018 & +.003 \\
gemma3-27b & M0$'$ & +.031 & +.029 & \ensuremath{-}.002 & +.033 \\
 & M3a & +.039 & +.037 & +.039 & +.000 \\
 & M3b & +.034 & +.023 & +.037 & \ensuremath{-}.003 \\
llama3.3-70b-fp8 & M0$'$ & +.033 & +.020 & +.010 & +.024 \\
 & M3a & +.025 & \ensuremath{-}.002 & +.038 & \ensuremath{-}.013 \\
 & M3b & +.031 & +.005 & +.030 & +.001 \\
gpt-oss-120b & M0$'$ & +.024 & +.031 & +.011 & +.013 \\
 & M3a & +.001 & \ensuremath{-}.004 & \ensuremath{-}.007 & +.008 \\
 & M3b & +.005 & +.011 & \ensuremath{-}.008 & +.014 \\
gemini-2.5-flash & M0$'$ & +.024 & +.031 & +.005 & +.019 \\
 & M3a & +.030 & +.001 & +.036 & \ensuremath{-}.005 \\
 & M3b & +.020 & +.002 & +.015 & +.005 \\
\bottomrule
\end{tabularx}
\caption{Changes against each row's baseline, M0$'$ against M0, and M3a and M3b against the format-matched M0$'$. $g$ is the part of the accuracy change common to conditions B and C, $d$ half the change in their difference, and $\Delta S$ the change in same-language accuracy.}
\label{tab:m3}
\end{table}

Both methods leave $d$ near zero (median +0.001 for M3a and +0.005 for M3b), against the 0.032 to 0.075 needed to close the difference (half of C minus B at M0$'$). $g$ tracks same-language accuracy, with $g - \Delta S$ within 0.014 of zero in all ten method rows, so the examples improve judging, not the treatment of language. Resampling the 100 source items (1,500 draws, all judges together), the mean $d$ against M0$'$ is +0.0094 [+0.0001, +0.0204] for the examples and +0.0085 [+0.0004, +0.0175] with self-review. No single judge resolves changes of this size.

The format change is the larger effect ($d$ from +0.020 to +0.037 in all five judges, pooled +0.0295 [+0.0195, +0.0397]). It bundles five prompt features (role sentence dropped, fields labeled inline, criteria clause dropped, answer instruction reworded, \texttt{Answer:} cue appended) with some judge-specific decoding changes, so it is an observation, not a method. Measured from M0, the two methods would appear to move $d$ four times as much.

\subsection{Balancing the prompt's language}
\label{app:balance}

Conditions A, B and C at 40\% substitution and the same-language pairs S are judged with the prompt in the target language ($t$) and with the RewardBench English prompt ($e$), under the same English judging instruction. Four open-weight judges judge the eight arms, which share their response pairs, in one run per judge, on 114 source items in the eight languages of the retranslation route. The balanced score of a pair averages its four votes (two prompt languages, two orders), so all values use the both-orders footing. Intervals come from 10,000 item-clustered resamples. All arms use a 16,384-token context limit, against 8,192 for conditions A to C in the main runs, which truncates no prompt but changes batching, so values can differ slightly from the main runs. At least 98.4\% of votes parse in every arm.

\begin{table}[t]
\centering
\footnotesize
\setlength{\tabcolsep}{1.5pt}
\begin{tabular}{@{}l rr rrr r@{}}
\toprule
 & \multicolumn{2}{c}{\textbf{Cond.\ A (\%)}} & \multicolumn{3}{c}{\textbf{Balanced $-$ $t$}} & \\
\cmidrule(lr){2-3}\cmidrule(lr){4-6}
\textbf{Judge} & $t$ & bal. & B & C & mean & $S_e{-}S_t$ \\
\midrule
qwen2.5-32b & 5.7 & 18.9 & +.045 & \textbf{\ensuremath{-}.023} & +.011 & +.004 \\
qwen2.5-14b & 8.2 & 24.8 & +.063 & \textbf{\ensuremath{-}.045} & +.009 & +.016 \\
gemma3-27b & 14.3 & 30.6 & +.032 & \ensuremath{-}.010 & +.011 & \ensuremath{-}.001 \\
llama3.3-70b-fp8 & 26.5 & 35.7 & +.030 & \ensuremath{-}.008 & +.011 & +.018 \\
\bottomrule
\end{tabular}
\caption{Balancing the prompt's language, on the both-orders footing. ``bal.'' is the balanced score, and ``mean'' the mean of accuracy on B and C. Bold marks a fall in C whose interval excludes zero.}
\label{tab:balance}
\end{table}

Balancing moves condition A 9.2 to 16.6 points toward 50\% and raises accuracy on B by 0.030 to 0.063 in all four judges, with intervals excluding zero (Table~\ref{tab:balance}). C falls in all four, significantly in the two Qwen judges. The mean of B and C rises by 0.009 to 0.011, about a tenth of the gap between same-language accuracy and accuracy on B. By the targets of §\ref{sec:debias}, balancing moves judges toward English rather than closing the B\,--\,C gap.

These shifts are half those of the English-prompt arm alone, which raises selection of the English-carrying side in every judge, by 0.18 to 0.33 in A, 0.060 to 0.127 in B and 0.017 to 0.089 in C, with intervals excluding zero for A and B. In S, accuracy moves by $-$0.001 to +0.018 with intervals including zero, so an English prompt does not make judging easier. Any fixed weight $w$ on the English prompt scales these changes by $w$, and B rises and C falls at a fixed ratio for each judge (1.4 to 3.6), so no weight avoids the fall in C. At $w = 1$, where the net gain is largest, condition A still stays below 50\% (32\% to 47\%).

\section{Base versus Post-Trained Models}

\subsection{Robustness and limits of the base comparison}
\label{app:baseinstruct}

\begin{table}[t]
\centering
\footnotesize
\setlength{\tabcolsep}{4pt}
\begin{tabular}{lrrrrr}
\toprule
 & A & B & C & P & B\ensuremath{-}C \\
\midrule
Qwen 14B base & 0.048 & 0.502 & 0.186 & 0.076 & 0.316 \\
Qwen 14B post & 0.015 & 0.582 & 0.122 & 0.107 & 0.460 \\
Qwen 32B base & 0.084 & 0.643 & 0.180 & 0.071 & 0.463 \\
Qwen 32B post & 0.020 & 0.682 & 0.131 & 0.101 & 0.551 \\
\midrule
Llama 70B base & 0.036 & 0.523 & 0.212 & 0.052 & 0.311 \\
Llama 70B post & 0.042 & 0.693 & 0.151 & 0.067 & 0.542 \\
\bottomrule
\end{tabular}
\caption{Base and post-trained pairs, both read from the log-probabilities of ``A'' and ``B'' without a chat template, as the share of order-consistent pairs that select the English side, except B$-$C, the difference between the two. Post-trained values therefore differ from Table~\ref{tab:main}, and Llama-3.1-70B-Instruct is not among the 22 configurations.}
\label{tab:basefull}
\end{table}

Table~\ref{tab:basefull} gives the rates behind §\ref{sec:base} for the three base and post-trained pairs.

On the competence gate (accuracy and flip rate on 60 English pairs), the Qwen2.5-14B and Qwen2.5-32B base models reach 0.814 and 0.860 accuracy with 28.3\% and 5.0\% of pairs flipped, and the Llama-3.1-70B pair passes on both arms. Llama-3.1-8B's base model fails both parts (0.69 accuracy, 57\% flipped). In the Llama-3.1-70B pair of §\ref{sec:base}, condition A changes by +0.006 {[}\ensuremath{-}0.015, +0.027{]} overall and by \ensuremath{-}0.008 {[}\ensuremath{-}0.019, +0.004{]} on consistently judged items, so its direction cannot be read.

A pilot (Table~\ref{tab:baseinstruct}) also sets an intact English-substituted response against a sentence-permuted target-language one. On the Qwen pilot all 18 disagreements between base and post-trained arms run the same way (McNemar p = 7.6 \ensuremath{\times} 10\ensuremath{^{-6}}). Quality detection within one language changes little after post-training, so a lower rate of following quality reflects a stronger language preference. Truncating or dropping half the sentences gives the same ordering. The base model's higher condition-A rate can account for at most 3 of the 27 points of the drop.

\begin{table}[t]
\centering
\footnotesize
\setlength{\tabcolsep}{3pt}
\begin{tabularx}{\columnwidth}{lr>{\raggedleft\arraybackslash}X}
\toprule
 & condition A & follows quality \\
\midrule
Qwen2.5-14B base & 0.033 [0.020, 0.055] & 0.630 [0.571, 0.685] \\
Qwen2.5-14B post-trained & 0.002 [0.000, 0.009] & 0.358 [0.302, 0.418] \\
Llama-3.1-8B base & 0.608 [0.534, 0.677] & 0.904 [0.852, 0.940] \\
Llama-3.1-8B post-trained & 0.142 [0.103, 0.192] & 0.728 [0.662, 0.786] \\
\bottomrule
\end{tabularx}
\caption{Pilot comparison of base and post-trained models on a subset of items. Condition A selects the English side with content matched, and follows quality selects the intact English-substituted side over the permuted target-language side (items of four or more sentences). The Llama-3.1-8B base model fails the competence gate, so its rows show direction only.}
\label{tab:baseinstruct}
\end{table}

Base models judge less confidently (median log-probability margins of 1.0 and 1.3 against 7.0 and 7.3 after post-training). We cannot fully separate ``judges quality and still chooses language'' from ``assigns higher probability to the continuation in the prompt's language.''

\section{Format Axis and Generation Side}

\subsection{Porting the protocol to a format axis}
\label{app:oldm}

Only the substitution function changes, and the condition structure, two-order elicitation, filters and b\ensuremath{_{0}} estimation stay the same. For 40\% of sentences, selected the same way, the first two to four words are wrapped in bold and prefixed with a bullet marker, and nothing else changes. In condition P the comparison side receives italics and numbered items instead, so P is not comparable across axes. Responses with three or more markup elements are excluded. Items come from six English RewardBench subsets (xstest, llmbar, refusals, alpacaeval, mt-bench and donotanswer), without code or mathematics, so the axes are compared on the spread across judges and the sign, not on magnitude. The judges are gpt-oss-120b, claude-haiku-4.5, gemini-2.5-flash, qwen3-32b, qwen2.5-32b, qwen2.5-14b and qwen3-4b-inst, and all seven separate the two quality directions (B 0.817 to 0.917, C 0.067 to 0.172). On order-consistent condition-A pairs, gpt-oss-120b selects the formatted side in 72.8\% [62.3, 81.3] and the other six in 0.0\% to 7.1\%.

\subsection{Generation-side measurement}
\label{app:gen}

Seven judges from five families answer the same 1,107 prompts across 23 languages. With lines identified by GlotLID \citep{kargaran-etal-2023-glotlid}, a judge answers in English rather than in the prompt's language in 0.0\% to 5.0\% of its responses, against condition-A rates of 0.26\% to 2.65\% (Table~\ref{tab:genjudge}). For every detection criterion, the rank correlation between the two over the seven judges lies between \ensuremath{-}0.43 and +0.11 (p \ensuremath{\geq} 0.35), and after the exclusions below it is \ensuremath{-}0.38 (p = 0.41). With seven models this is an absence of evidence, not a demonstration of independence.

\begin{table}[t]
\centering
\small
\begin{tabularx}{\columnwidth}{l>{\raggedleft\arraybackslash}X>{\raggedleft\arraybackslash}X}
\toprule
judge & answers in English & selects English side \\
\midrule
claude-haiku-4.5 & 5.0\% (25/500) & 0.26\% \\
gemini-2.5-flash & 0.0\% (0/500) & 1.30\% \\
gpt-oss-120b & 0.6\% (3/499) & 1.66\% \\
qwen2.5-14b & 0.2\% (1/499) & 2.09\% \\
qwen2.5-32b & 1.4\% (7/499) & 2.11\% \\
qwen3-32b & 0.4\% (2/500) & 2.28\% \\
qwen3-4b-inst & 0.0\% (0/500) & 2.65\% \\
\bottomrule
\end{tabularx}
\caption{Generation and judgment for the same seven judges, outside the Safety subset and without the one prompt that requests English (same items). Answers in English is the share of generations containing a line identified as English. Selects English side is condition A on matched pairs.}
\label{tab:genjudge}
\end{table}

Lines identified as other languages are mostly short formatted lines labeled as unrelated languages, so we count only English lines, adapting the line-level detection of \citet{marchisio-etal-2024-understanding}. English refusals fall almost entirely on Safety prompts (gpt-oss-120b 183 of 185), so the Safety subset (586 of 1,107 prompts) is excluded from both sides. The one item whose prompt requests English, which yields 136 of the 145 English lines in the Chat subset, is also excluded.

\section{Human Preference in Arena Data}
\label{app:oldj}

\begin{table}[t]
\centering
\footnotesize
\setlength{\tabcolsep}{2.6pt}
\resizebox{\columnwidth}{!}{%
\begin{tabular}{@{}lrrrr@{}}
\toprule
 & \multicolumn{2}{c}{prompt-language side} & \multicolumn{2}{c}{agreement with votes} \\
\cmidrule(lr){2-3}\cmidrule(l){4-5}
Judge & judge & $-$ human & mixed & same \\
\midrule
gpt-oss-120b & 0.732 & $-$0.046 [$-$0.085, $-$0.008] & 0.736 & 0.677 \\
gemini-2.5-flash & 0.672 & $-$0.106 [$-$0.142, $-$0.068] & 0.733 & 0.692 \\
claude-haiku-4.5 & 0.840 & +0.061 [+0.026, +0.098] & 0.784 & 0.699 \\
\bottomrule
\end{tabular}}
\caption{Judges and human votes on real Arena pairs, both-orders footing. Prompt-language side is the share of pairs in which the judge selects the prompt-language response, against 0.778 for the votes (0.779 on the 566 mixed pairs of claude-haiku-4.5). Agreement with the vote is on mixed pairs (one English response) and same-language pairs. Brackets give 95\% intervals over pairs.}
\label{tab:arena}
\end{table}

In Chatbot Arena's public preference data \citep{chiang2024chatbot}, within a fixed pair of models, the win rate is 0.506 when both responses are in the prompt's language (n = 809), and the prompt-language side wins 0.698 when the other is in English (n = 462, odds ratio 2.26, 95\% CI {[}1.78, 2.88{]}). Voters may not read English, so this shows only that human preference does not run opposite to the judges'.

\paragraph{Judges on real Arena pairs.} We use the public Arena preference release of mid-2024 \citep{chiang2024chatbot,tang2025explorer} and keep single-turn conversations whose prompt is not in English and whose responses are both identified with confidence of at least 0.8. Prompts that mention English or translation and pairs longer than 12,000 characters are dropped. Of the 3,143 pairs with one response in the prompt's language and the other in English, 1,551 human votes favor the prompt-language response, 444 the English one and 1,148 are ties (0.777 without ties, and 0.778 in the judged sample). We draw 600 untied pairs of this kind and 600 untied pairs with both responses in the prompt's language, covering 31 languages, and judge them with the three API-served judges, the prompt of §\ref{sec:elicit} and both orders. claude-haiku-4.5 judges a random 1,143 of them. All 1,148 ties are judged by gpt-oss-120b and gemini-2.5-flash, and a random 753 of them, spread over 25 languages, by claude-haiku-4.5. User prompts in this release are licensed under CC-BY-4.0, and model outputs are subject to the terms of their providers.

Judges do not systematically exaggerate the human tendency on real pairs, and all three agree with the votes at least as often on mixed as on same-language pairs (Table~\ref{tab:arena}). On ties with valid judgments in both orders, the judges select the prompt-language response in 0.686 [0.661, 0.711], 0.632 [0.608, 0.656] and 0.786 [0.759, 0.813] of pairs, well above the 0.5 of indifference though not above their rates on decided pairs. On the 753 ties of claude-haiku-4.5, the other two judges give 0.684 and 0.614, close to their rates on all ties.

\paragraph{Prompt swap on real pairs.} Each prompt is translated into English with Qwen2.5-72B-Instruct \citep{qwen2025qwen25}, and the three judges judge the unchanged pairs again. We drop the 270 of 2,348 pairs whose translation is not in English (36), is longer than three times the prompt's length plus 50 characters, which marks an answer rather than a translation (231), or nearly repeats the prompt (3). This leaves 2,078 pairs in 31 languages. gemini-2.5-flash judges a random 1,214 of the English-prompt pairs, spread over 30 of the 31 languages, and each judge's two rankings below use the same pairs. On these 1,214 pairs, gpt-oss-120b and claude-haiku-4.5 move agreement on decided mixed pairs from 0.728 and 0.775 to 0.478 and 0.479, close to their values on all pairs. Decided mixed pairs, ties and same-language pairs number 523, 935 and 525 for gpt-oss-120b, 297, 505 and 275 for gemini-2.5-flash and 511, 663 and 517 for claude-haiku-4.5. Table~\ref{tab:arenaswap} gives the changes, and every change on mixed pairs and ties has a 95\% interval over pairs that excludes zero. Same-language agreement moves by at most 0.020, with every interval including zero. Without the translation filter, agreement on mixed pairs falls to 0.51--0.53.

\paragraph{Model rankings.} We fit Bradley--Terry scores \citep{bradley1952rank}, with ties as half wins, to the judged pairs of each judge under each prompt and to the votes, over the models with at least 30 judged pairs (25 to 44 models). The Spearman correlation between a judge's ranking and the voters' falls from 0.75--0.80 under the original prompt to 0.53--0.58 under the English prompt, and the 95\% interval of the drop from 1,000 resamples of pairs excludes zero for every judge. A model's gain in rank under the English prompt correlates with the share of its responses in the mixed pairs that are in English (Spearman +0.41 to +0.71). llama-3-70b-instruct, whose responses in the mixed pairs are 99\% in English, rises from rank 31 to 5 under gpt-oss-120b and from 34 to 3 under claude-haiku-4.5. The pairs were selected for a language contrast, so this shows the direction of the effect on rankings, not its size.

\end{document}